\documentclass[10pt,twocolumn,letterpaper]{article}
\usepackage[pagenumbers]{cvpr}  %

\usepackage{cuted} %

\usepackage{currfile} %

\usepackage{caption} %

\usepackage{booktabs}
\usepackage{amsmath,amssymb}
\usepackage{graphicx}
\usepackage{wrapfig}   %
\usepackage{multirow}
\usepackage{enumitem}  %
\usepackage{makecell}
\usepackage{colortbl}
\usepackage{placeins}        %
\usepackage{algorithm}
\usepackage{algpseudocode}
\definecolor{cvprblue}{rgb}{0.21,0.49,0.74}
\definecolor{gaingreen}{rgb}{0.0,0.50,0.22}   %
\definecolor{gainred}{rgb}{0.75,0.10,0.10}    %
\usepackage[pagebackref,breaklinks,colorlinks,allcolors=cvprblue]{hyperref}
\hypersetup{pdftitle={}, pdfauthor={}, pdfsubject={}, pdfkeywords={}, pdfcreator={}, pdfproducer={}}
\newif\iffinal
\newcommand{\pending}[1]{\iffinal\errmessage{paper_w6: pending result left in the final build: #1}\else{\color{red}\textbf{[pending #1]}}\fi}

\newcommand{\vparagraph}[1]{\par\vspace{2pt}\noindent\textbf{#1}\enspace}


\newcommand{\vq}{\boldsymbol{q}}
\newcommand{\vg}{\boldsymbol{g}}
\newcommand{\vb}{\boldsymbol{b}}
\newcommand{\B}{\mathcal{B}}

\newcommand{\NN}{\mathrm{NN}}

\makeatletter
\DeclareRobustCommand{\supp}[1]{Supp.~Mat\@ifnextchar.{}{.\@}}  %
\makeatother

\newcommand{\captabencoders}{\textbf{BrainPC improves each of the five most recent published encoders, with the CLIP model of its paper and towards InternViT-6B and DINOv2-g.}
Top-1, cosine $\rightarrow$ BrainPC with the gain in green, without calibration and after full fine-tuning on 627 labelled images (top-5 in \supp{A}).
SATTC-ATM is SATTC's backbone without its test-time correction.
Levels follow our setting, not each paper's protocol (queries average 40 repetitions, whitening fitted on the recording, its 827 images held out); ATM-S towards InternViT-6B ($^{*}$) and LVBP towards the new image models need small changes to train (\supp{A}).
$^{\ddagger}$large, $^{\dagger}$reliable (\cref{sec:setup}), unmarked gains positive but not reliable.}

\newcommand{\captabcalib}{\textbf{BrainPC adds 2.5 to 2.7 points of top-1 on top of every calibration of the encoder with 627 labels, for every user, and 2.3 on an upper bound tuned on test data.}
Top-1 of 13 encoders with cosine scoring, the gain of each calibration alone, and the gain BrainPC adds on top of it with its 95\% interval (200 recorded images as bank).
The last row tunes fine-tuning on the test data, an upper bound. $^{\ddagger}$large (\cref{sec:setup}).}

\newcommand{\captabbanks}{\textbf{Each hubness correction gains more from the user's bank than from its paper's bank, reliably in 11 of 14 cases.}
Top-1 gain over cosine without encoder calibration on EEG (fMRI pools the five encoders of \cref{tab:fmri}), with the paper's bank (the training people's responses, seven to nine times larger) and with the user's whole recording; with NNN this is BrainPC with all 827 recorded images as the bank (200 in \cref{tab:calib}).
$^{\S}$Separate round, fMRI over four encoders, own Holm families (\supp{C}). $^{\ddagger}$large, $^{\dagger}$reliable (\cref{sec:setup}).}

\newcommand{\captabfmri}{\textbf{BrainPC improves every fMRI encoder on NSD, for each of the eight people.}
Top-1 and top-5 (200-way), cosine $\rightarrow$ BrainPC, with the user's 1,000 unlabelled responses as bank.
MLP and CNN are trained on the seven other people towards OpenCLIP ViT-bigG; labelled head, a linear head on the user's labels; ZEBRA, a published zero-shot encoder.
Last column, top-1 with the user's bank minus an equally large bank of other people's.
$^{\ddagger}$large, $^{\dagger}$reliable, all eight agreeing (\cref{sec:setup}).}

\DeclareRobustCommand{\supp}[1]{Appendix~\ref{sec:s#1}}
\newcommand{\mref}[1]{\ref{#1}}
\newcommand{\Msec}[1]{Sec.~\ref{#1}}

\newcommand{\Mtab}[1]{Tab.~\ref{#1}}
\newcommand{\lrg}{$^{\ddagger}$}     %
\newcommand{\rel}{$^{\dagger}$}      %
\newcommand{\dnl}{$^{\circ}$}        %
\newcommand{\gn}[1]{\textcolor{gaingreen}{#1}}
\newcommand{\ls}[1]{\textcolor{gainred}{#1}}
\AtBeginDocument{\crefname{appendix}{Sec.}{Secs.}\Crefname{appendix}{Section}{Sections}}
\algrenewcommand\algorithmicrequire{\textbf{Input}}
\algrenewcommand\alglinenumber[1]{\footnotesize #1}

\finaltrue  %
\usepackage{xcolor}

\title{Brain-Guided Personalized Calibration for\\EEG-to-Image Retrieval Beyond Encoder Adaptation}  %
\author{Kilichbek Haydarov$^{1}$ \quad Xuhui Liu$^{1}$ \quad Yuqian Fu$^{1}$ \quad Yanchen Wang$^{2}$\\
Hernando Ombao$^{1}$ \quad Ehsan Adeli$^{2}$ \quad Mohamed Elhoseiny$^{1}$\\[3pt]
$^{1}$King Abdullah University of Science and Technology \quad $^{2}$Stanford University}

\begin{document}
\maketitle
\begin{abstract}
EEG-to-image retrieval encoders generalise poorly to unseen subjects, which motivates calibrating the encoder to each new subject, the user, with labelled recordings or unlabelled test-time adaptation. We show that such calibration leaves a systematic retrieval bias, as the user's predictions remain concentrated on a small set of gallery images, known as hubs. These hubs are partly specific to the user and stable across recording sessions. The bias they cause persists after fine-tuning, and averaging more repeated EEG responses makes the errors more systematic. 
To address this residual bias, we introduce Brain-Guided Personalized Calibration (\textbf{BrainPC}), which takes a short unlabelled recording of the user, made before use, as the bank of an existing hubness correction. BrainPC estimates a penalty for each gallery image from the user's own responses, so that each query is then scored on its own, without updating the encoder. On THINGS-EEG2, BrainPC improves each of 13 EEG encoders, including the five most recent published ones. With 627 labels, it adds 2.5 to 2.7 points of top-1 accuracy, 17 to 21\% more, on top of every encoder calibration chosen without test data, from a linear head to full fine-tuning. Its gain grows with the label budget, reaching 8.5 points on four encoders fully fine-tuned on all the user's labels, so that half the labelled data with BrainPC outperforms all of it without.
Transductive corrections fitted on the test batch gain more when that batch is balanced or well averaged, as on the benchmark, but BrainPC needs no batch and its gain does not depend on one. BrainPC also improves fMRI retrieval for all eight people in NSD.
\end{abstract}

\section{Introduction}
\label{sec:intro}
\begin{figure}[t]
  \centering
  \IfFileExists{figures/fig1_concept.pdf}{\includegraphics[width=\columnwidth]{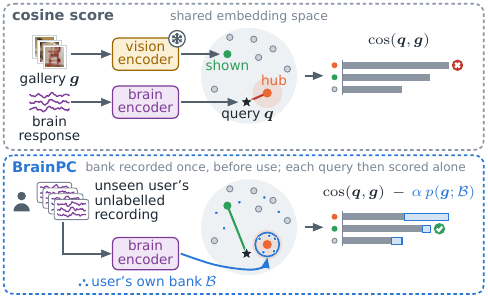}}{\IfFileExists{figures/fig_concept_col.png}{\includegraphics[width=\columnwidth]{figures/fig_concept_col.png}}{\fbox{\parbox[c][1.8in]{0.95\columnwidth}{\centering\pending{figure concept}}}}}
  \caption{\textbf{Brain-Guided Personalized Calibration (BrainPC).} An unseen user's queries $\vq$ land near hubs, so a hub is retrieved instead of the shown image (top). Penalising each gallery image $\vg$ by its similarity $p(\vg;\B)$ to the user's own bank $\B$, the encoded responses of their unlabelled recording, removes the pull before use, and the shown image is retrieved (bottom).}
  \label{fig:concept}
\end{figure}

Brain decoding aims to recover what a person sees from their brain activity. A common formulation is retrieval, in which a brain encoder maps the brain response into the embedding space of a pretrained vision model and the closest image is retrieved from a \emph{gallery} of candidate images~\cite{song2024nice,li2024atm,wu2025ubp,benchetrit2023brain,scotti2024mindeye2}. Such encoders work well for the people they were trained on but much less well for unseen subjects, because responses to the same image differ from person to person, a problem known as inter-subject variability~\cite{seghier2018intersubject,saha2020intra}. Since labelled brain data are slow and costly to collect, and retraining an encoder for every new person is impractical, the standard remedy is a cheap calibration of the encoder to the new person, the \emph{user}, either by fine-tuning it on a short labelled session~\cite{scotti2024mindeye2,kneeland2026enigma,hu2022lora} or by adapting it without labels at test time~\cite{wang2021tent,liang2020shot,he2020euclideanalignment,zanini2018riemannian}. Both remedies change how the user's responses are encoded. We ask whether calibrating the encoder is enough.

\begin{figure*}[t]
  \centering
  \IfFileExists{figures/fig2_labels.pdf}{\includegraphics[width=\textwidth]{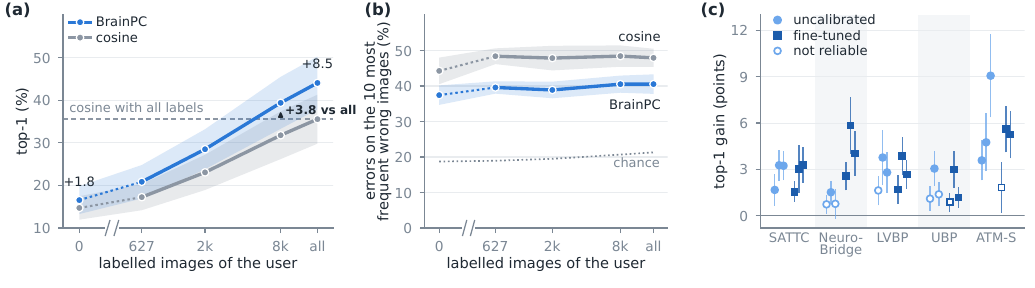}}{\fbox{\parbox[c][1.9in]{0.97\textwidth}{\centering\pending{figure teaser}}}}
  \caption{\textbf{BrainPC's gain grows with the user's labels, which leave the errors concentrated.}
  (a)~\emph{More labels, larger gain.} Top-1 of four encoders (UBP, and NICE, SATTC-ATM and NeuroBridge towards InternViT-6B) fine-tuned on more of the user's labelled images with batch-norm statistics updated, unlike \cref{tab:calib} (log scale, all being 15,713); the arrow marks half the labels with BrainPC beating all of them without.
  (b)~\emph{Errors stay concentrated.} Share of wrong answers going to the ten most frequent wrong images (dotted, chance).
  (c)~\emph{Every recent encoder gains.} Top-1 gain for the five most recent encoders, each towards three image models (left to right, the CLIP model of its paper, InternViT-6B and DINOv2-g), uncalibrated (circles) and fine-tuned (squares); hollow, not reliable.
  Means and 95\% intervals over ten users, THINGS-EEG2.}
  \label{fig:teaser}
\end{figure*}

We study this question on THINGS-EEG2~\cite{gifford2022thingseeg2}, the standard benchmark for EEG-to-image retrieval, and find that it is not enough. The problem that calibration leaves behind is known from high-dimensional retrieval in general. A few gallery images, called \emph{hubs}, end up close to many different responses and are retrieved far more often than they should be~\cite{radovanovic2010hubs}. For a new user, a large share of the encoder's wrong answers go to such hubs, whatever image the user actually saw (\cref{fig:teaser}b). Calibrating the encoder raises accuracy, but the remaining errors still go largely to hubs, and often to the same hubs as before (\cref{sec:observe} and \supp{E}).

Hubness has standard remedies that rescore the gallery instead of changing the encoder. They come from word translation and cross-modal retrieval, and each lowers the score of gallery items that lie close to many entries of a reference set of example queries, called a \emph{bank}. QB-Norm in text-to-video retrieval and NNN in image-text retrieval take the captions of the training set as their bank~\cite{bogolin2022qbnorm,chowdhury2024nnn}, and CSLS in word translation takes the words being translated~\cite{conneau2018word}. In brain decoding, the counterparts are the responses of the people the encoder was trained on, or the new user's own responses at test time. Two recent methods for cross-subject EEG retrieval, SATTC~\cite{huang2026sattc} and SCORE~\cite{cui2026score}, also correct the scores at test time, but they estimate their corrections from the user's test responses, a batch or a window of them, rather than from data recorded in advance.

Despite these advances, current approaches leave three gaps when a new user arrives. \textbf{\emph{(1) Calibration stops at the encoder.}} Labelled fine-tuning and test-time adaptation change how the user's responses are encoded but leave the scoring of the gallery untouched, although a large share of the remaining errors still go to hubs, often the same ones. \textbf{\emph{(2) The bank cannot see the user.}} Hubness corrections take their bank from the people the encoder was trained on or from the test batch, so none can account, before use, for hubs that belong to one user. \textbf{\emph{(3) Test-time corrections need a batch.}} Those for cross-subject EEG must first collect a batch of test responses. They are evaluated on the benchmark's test block, where every image appears exactly once, a composition that real use rarely provides and that is known to flatter such methods~\cite{veilleux2021realistic}.

Which responses go into the bank matters, because hubs come in two kinds. \emph{Shared hubs} attract the responses of most users of an encoder, so other people's responses reveal them, whereas \emph{personal hubs} attract mainly one user's responses, consistently across that user's own sessions (\cref{fig:why}). Personal hubs come from how the user's responses are encoded, not from the images, and largely survive calibrating the encoder on the user's labels (\cref{sec:why}). We call the attraction of a user's responses towards their personal hubs the user's \emph{pull}. Averaging repeated presentations, as EEG benchmarks do, cancels random noise but not the pull, so with more averaging the user's errors become more systematic (\supp{E}).

We therefore build the bank from the user. Before use, the user watches images for a few minutes without giving labels, and the encoded responses form the bank of a standard hubness correction. The correction is computed once and then fixed, so each later response is scored on its own. We call this Brain-Guided Personalized Calibration (\textbf{BrainPC}, \cref{fig:concept}). To our knowledge, no work has built the bank from the new user's responses to other images, recorded before use. The gain comes from the bank, not the operator, so BrainPC can use existing corrections unchanged. Our main results use nearest-neighbour normalisation (NNN)~\cite{chowdhury2024nnn}, chosen by a procedure that never sees the user's data, and SATTC's whitening and adaptive CSLS perform as well when fed the same recording. With uncalibrated EEG encoders and the five fMRI encoders, the bank-based corrections we test gain more from the user's bank than from their usual training bank in 11 of 14 cases, roughly twice as much for NNN and QB-Norm on EEG. What the recording supplies is the user's location, their mean response, since on EEG other people's responses moved to that mean serve as well as the user's own. Once an EEG encoder is calibrated, a nine times larger bank of other people's responses serves nearly as well, while on fMRI the user's own bank stays ahead after calibration.

On THINGS-EEG2, BrainPC improves each of 13 encoders, including the five most recent published ones. With 627 labels, it adds 2.5 to 2.7 points of top-1 on top of every encoder calibration chosen without test data, from a linear head to full fine-tuning. Its gain grows with the labels, to 8.5 points with all of them, so that half the labelled data with BrainPC outperforms all of it without. It also improves fMRI retrieval for every person in NSD~\cite{allen2022nsd}. Because its correction is fixed before use, BrainPC is \emph{inductive} and scores each response from the first one, whereas \emph{transductive} corrections such as CSLS on the test batch, SATTC and SCORE must first see test responses. Fitted on a balanced or well-averaged batch such as the benchmark's, they gain more than BrainPC, by up to 5.2 points, after seeing 20 to 50 responses. BrainPC's gain is reliable on every batch we test, whereas each transductive correction fails on some. On strongly skewed streams of responses averaged over 10 or 20 presentations, BrainPC matches or beats them (\cref{sec:batch}).

Our contributions are threefold.
\begin{itemize}[leftmargin=*,itemsep=1pt,topsep=2pt,parsep=0pt]
  \item We show that calibrating a cross-subject brain encoder leaves a new user's hubs largely in place, separate the user's personal hubs from the shared ones, and trace the personal hubs to a pull in the user's responses that averaging amplifies.
  \item We introduce Brain-Guided Personalized Calibration (BrainPC), which feeds a short unlabelled recording of the user to an existing hubness correction chosen without the user's data, and show that it adds to every encoder calibration we test, across 13 EEG encoders and on fMRI.
  \item We show that the lead of transductive corrections depends on the size and composition of the test batch, and derive a practical recipe for what to record, for how long, and when a transductive correction is the better choice (\cref{sec:recipe}).
\end{itemize}

\section{Related work}
\label{sec:related}

\vparagraph{Cross-subject brain decoding.}
Brain encoders that retrieve images through a vision model's embedding space are usually trained and evaluated within one person~\cite{zhang2025cognitioncapturer}, and most also report a setting in which one person is held out~\cite{song2024nice,li2024atm,wu2025ubp,zhang2026neurobridge,liu2026lvbp}.
An MEG encoder shares one network across people with a layer for each~\cite{benchetrit2023brain}, fMRI encoders have been designed to serve new subjects~\cite{wang2024mindbridge,wang2025zebra}, and encoders are fine-tuned on a new person's labelled responses, from an hour of fMRI~\cite{scotti2024mindeye2} to about 15 minutes of EEG~\cite{kneeland2026enigma}.
Brain-computer interfaces align each person's data to a common reference without labels~\cite{he2020euclideanalignment,zanini2018riemannian,rodrigues2019rpa,vidaurre2011unsupervised}, and functional alignment maps people into a shared space from their responses to common stimuli~\cite{haxby2011hyperalignment,chen2015srm}.
All of these change the encoder or its input.
We keep only the simplest, whitening each user's input with their own recording (\cref{sec:setup}), calibrate the gallery on top, and show that this adds to calibrating the encoder.

\vparagraph{Hubness and bank-based corrections.}
Nearest-neighbour retrieval in high dimensions concentrates on hubs~\cite{radovanovic2010hubs,feldbauer2019hubness}, also when a regression maps inputs into a semantic space~\cite{dinu2015hubness,shigeto2015ridge}.
Most corrections lower the score of gallery items that lie close to many entries of a bank, and they differ mainly in where the bank comes from.
In word translation, CSLS~\cite{conneau2018word} and the inverted softmax~\cite{smith2017inverted} use the words being translated.
In cross-modal retrieval, QB-Norm~\cite{bogolin2022qbnorm} and NNN~\cite{chowdhury2024nnn} use queries from the training set, and DBNorm~\cite{wang2023dbnorm} and dual-bank Sinkhorn normalisation~\cite{pan2025dbsn} add a bank of gallery items.
Centring~\cite{suzuki2013centering,hara2015localized,zhou2023dn} and mutual proximity~\cite{schnitzer2012mp} pursue the same goal with statistics of the whole data set.
The closest analogue to a per-user bank is speaker verification, where scores are normalised against a cohort of impostor speakers, chosen separately for each speaker in adaptive variants~\cite{auckenthaler2000tnorm,sturim2005adaptivecohort,matejka2017asnorm}.
Label-shift correction~\cite{lipton2018bbse} and logit adjustment~\cite{menon2021logitadjustment} likewise shift each class's score by an offset that does not depend on the input, as \cref{eq:score} does for each gallery image.
None of these builds the bank from a short recording of the new user, which is where our analysis of personal hubs points.

\vparagraph{Test-time and transductive corrections.}
Test-time adaptation updates a model on unlabelled test data~\cite{wang2021tent,liang2020shot,niu2023sar,gong2022note}, also in cross-modal retrieval~\cite{li2024tcr}, and transductive methods adjust the predictions for a whole batch of test inputs~\cite{boudiaf2022lame}, as CSLS on the test queries does in within-subject EEG retrieval~\cite{wang2026nvol}.
For cross-subject EEG retrieval, SATTC~\cite{huang2026sattc} whitens the queries, rescales similarities with an adaptive CSLS and fuses a structural expert, all estimated on the test queries or on a window of them, and SCORE~\cite{cui2026score} matches a new subject's moments to the gallery's and aligns their coordinates with an orthogonal map fitted to landmarks in a batch of test queries, while its full form also changes how the encoder is trained.
SATTC's adaptive CSLS already lowers the gallery images that attract a held-out subject's test responses, or a window of them; BrainPC takes that penalty from a recording made before use, of images outside the gallery.
These methods draw their statistics from the test batch, and balanced batches are known to flatter such transductive methods~\cite{veilleux2021realistic}.
BrainPC is fixed before the first test response, and \cref{sec:batch} compares the two kinds under batches of different composition.

\section{Brain-Guided Personalized Calibration}
\label{sec:method}

\subsection{Problem formulation}
An encoder trained on other people, its \emph{training people}, embeds a new person's brain response to an image, the \emph{query} $\vq$, and ranks a \emph{gallery} of image embeddings $\vg$ by cosine similarity.
Before the first query, Brain-Guided Personalized Calibration (BrainPC) has the encoder, calibrated or not, the gallery, the training people's data and a short unlabelled recording of the new person, the \emph{user}, of images outside the gallery; it uses no test response and no label, and it changes only how each gallery image is scored, so it combines with any calibration of the encoder.

\subsection{Personalized score calibration}
Most hubness corrections that use a bank score a query $\vq$ against a gallery image $\vg$ as
\begin{equation}
  s(\vq,\vg;\B) \;=\; \cos(\vq,\vg) \;-\; \alpha\, p(\vg;\B),
  \label{eq:score}
\end{equation}
where $p(\vg;\B)$ summarises how similar the members of the bank are to $\vg$.
Nearest-neighbour normalisation (NNN)~\cite{chowdhury2024nnn} takes the mean over the $k$ members most similar to $\vg$, $p(\vg;\B)=\frac{1}{k}\sum_{\vb\in\NN_k(\vg;\B)}\cos(\vb,\vg)$, and CSLS~\cite{conneau2018word} ranks the gallery as NNN does with $\alpha=0.5$.
Centring~\cite{suzuki2013centering}, the inverted softmax~\cite{smith2017inverted,bogolin2022qbnorm}, AS-norm~\cite{matejka2017asnorm}, QB-Norm's dynamic form~\cite{bogolin2022qbnorm} and mutual proximity~\cite{schnitzer2012mp} use other summaries of the same similarities or add a rule for each query (\supp{C}).
With the test queries as the bank, \cref{eq:score} is the gallery term of CSLS on the batch, which SATTC~\cite{huang2026sattc} adapts per image and can freeze after a window of test responses; BrainPC keeps the operator and changes the bank, from training data or test queries (\cref{sec:related}) to the user's own responses, recorded before use.
Because $p$ depends only on the gallery and the bank, BrainPC computes it once before use and then scores each query alone, at the cost of cosine scoring and one subtraction per gallery image, with no gradient step.
With the user's bank, $p(\vg;\B)$ is large for a gallery image that the user's responses land near, whatever the user was viewing, and we call it the user's \emph{pull} towards that image.
BrainPC uses NNN, chosen without the user as below, with $\alpha\in\{0.25, 0.5, 0.75, 1\}$ and $k$ equal to 1, 5 or 10\% of the bank (2, 10 or 20 of 200); the median choice is $\alpha=0.75$ with $k=10$ of 200, and any $k$ from 10 to 100 gives 1.95 to 2.17 points of top-1 without encoder calibration, for every user.

\subsection{Pre-use bank construction}
\label{sec:bank}
Before use, the user views images outside the gallery for a few minutes and gives no labels.
The bank $\B$ holds the encoded responses, one per image with its repetitions averaged, fixed before the first query.
Labels for other recorded images, if any, serve only the encoder calibration.

\subsection{Choosing the correction without the user}
Neither the hubness correction nor its two settings, $\alpha$ and $k$, were chosen on the user.
Each training person in turn plays a new user, with half of their recorded responses as the bank and the other half as queries, and the correction and settings with the best mean top-1 are kept.
Among plain cosine and the seven corrections above, this criterion selects NNN for all ten users and for 12 of the 13 encoders (\supp{C}).

\section{Experimental setup}
\label{sec:setup}
\IfFileExists{tables/tab_calib_v3.tex}{\begin{table}[t]
\centering
\footnotesize
\setlength{\tabcolsep}{3.2pt}
\sbox0{%
\begin{tabular}{@{}lcccc@{}}
\toprule
Calibration of the encoder & \scriptsize\begin{tabular}[b]{@{}c@{}}top-1,\\cosine\end{tabular} & \scriptsize\begin{tabular}[b]{@{}c@{}}calibration\\alone\end{tabular} & \scriptsize\begin{tabular}[b]{@{}c@{}}BrainPC on top\\{}[95\% interval]\end{tabular} & \scriptsize\begin{tabular}[b]{@{}c@{}}BrainPC,\\top-5\end{tabular} \\
\midrule
\multicolumn{5}{@{}l}{\textit{Without labels}} \\
none & 11.9 & 0 & \textcolor{gaingreen}{\textbf{+2.0}}$^{\ddagger}$ {\scriptsize[1.1, 2.9]} & \textcolor{gaingreen}{+3.3}$^{\ddagger}$ \\
Tent~\cite{wang2021tent} & 7.5 & \textcolor{gainred}{$-$4.4} & \textcolor{gaingreen}{\textbf{+3.5}}$^{\ddagger}$ {\scriptsize[2.8, 4.2]} & \textcolor{gaingreen}{+7.4}$^{\ddagger}$ \\
\addlinespace[2pt]
\multicolumn{5}{@{}l}{\textit{With the labels of 627 recorded images}} \\
linear head & 12.7 & \textcolor{gaingreen}{+0.8} & \textcolor{gaingreen}{\textbf{+2.5}}$^{\ddagger}$ {\scriptsize[1.8, 3.3]} & \textcolor{gaingreen}{+4.2}$^{\ddagger}$ \\
last layer & 13.8 & \textcolor{gaingreen}{+1.9} & \textcolor{gaingreen}{\textbf{+2.6}}$^{\ddagger}$ {\scriptsize[1.8, 3.4]} & \textcolor{gaingreen}{+4.2}$^{\ddagger}$ \\
low-rank adapters & 13.3 & \textcolor{gaingreen}{+1.4} & \textcolor{gaingreen}{\textbf{+2.7}}$^{\ddagger}$ {\scriptsize[1.9, 3.6]} & \textcolor{gaingreen}{+4.7}$^{\ddagger}$ \\
full fine-tuning & 14.6 & \textcolor{gaingreen}{+2.8} & \textcolor{gaingreen}{\textbf{+2.5}}$^{\ddagger}$ {\scriptsize[1.5, 3.4]} & \textcolor{gaingreen}{+3.8}$^{\ddagger}$ \\
\midrule
full fine-tuning, test-tuned & 16.0 & \textcolor{gaingreen}{+4.1} & \textcolor{gaingreen}{\textbf{+2.3}}$^{\ddagger}$ {\scriptsize[1.5, 3.2]} & \textcolor{gaingreen}{+3.5}$^{\ddagger}$ \\
\bottomrule
\end{tabular}}%
\ifdim\wd0>\columnwidth\resizebox{\columnwidth}{!}{\usebox0}\else\usebox0\fi
\providecommand{\captabcalib}{\pending{caption}}
\caption{\captabcalib}
\label{tab:calib}
\end{table}
}{\IfFileExists{tables/tab_calib_v2.tex}{\input{tables/tab_calib_v2}}{}}%

\vparagraph{Task and data.}
We study 200-way retrieval of unseen concepts on THINGS-EEG2~\cite{gifford2022thingseeg2}.
Ten people each viewed 16,540 training images four times and 200 test images 80 times over four sessions, and the 200 test concepts appear nowhere in training.
We hold out one person at a time as the user and train each encoder on the other nine.
The queries are the user's responses to the test images, and the gallery holds their image-model embeddings.
We report top-1 and top-5 in percent, and differences in points.

\vparagraph{The recording.}
Before the test each user contributes the recording of \cref{sec:bank}, their responses to 827 training images that no encoder was trained on, two repetitions each, all from sessions 1 and 2.
Queries average the 40 repetitions of sessions 3 and 4 rather than all 80, so that the recording precedes every query, as it would in use.
THINGS-EEG2 is released whitened with the statistics of each session, the test sessions included; we fit the whitening on the recording alone, for every method, so the whitening carries nothing from the test sessions.
Whitening each user with their own recording amounts to Euclidean alignment~\cite{he2020euclideanalignment} with a shrinkage estimate of the covariance, so every THINGS-EEG2 number, cosine included, is measured after aligning the user's input; this is the counterpart of the subject-adaptive whitening behind most of SATTC's reported gain, 4.5 of its 5.6 points of top-1~\cite{huang2026sattc}, so we compare gains over this aligned baseline rather than levels across papers.
BrainPC uses the responses to 200 of the recorded images, about 80 seconds of viewing, as its bank, and no labels.
The labelled encoder calibrations use the labels of the other 627 images, so that every row of \cref{tab:calib} shares one bank.

\IfFileExists{tables/tab_encoders_v3.tex}{\begin{table*}[t]
\centering
\footnotesize
\setlength{\tabcolsep}{3.2pt}
\sbox0{%
\begin{tabular}{@{}lllcc@{\hspace{8pt}}cc@{\hspace{8pt}}cc@{}}
\toprule
 & & & \multicolumn{2}{c}{CLIP model of the encoder's paper} & \multicolumn{2}{c}{InternViT-6B} & \multicolumn{2}{c}{DINOv2-g} \\
\cmidrule(lr){4-5}\cmidrule(lr){6-7}\cmidrule(l){8-9}
Encoder & Venue & CLIP model & no calibration & full fine-tuning & no calibration & full fine-tuning & no calibration & full fine-tuning \\
\midrule
SATTC-ATM~\cite{huang2026sattc} & CVPR'26 & ViT-H/14 & 10.9$\,\rightarrow\,$12.5$_{\textcolor{gaingreen}{\scriptstyle\mathrm{+1.7}}}^{\ddagger}$ & 13.7$\,\rightarrow\,$15.2$_{\textcolor{gaingreen}{\scriptstyle\mathrm{+1.5}}}^{\ddagger}$ & 16.6$\,\rightarrow\,$19.9$_{\textcolor{gaingreen}{\scriptstyle\mathrm{+3.3}}}^{\ddagger}$ & 22.0$\,\rightarrow\,$25.0$_{\textcolor{gaingreen}{\scriptstyle\mathrm{+3.0}}}^{\ddagger}$ & 14.0$\,\rightarrow\,$17.3$_{\textcolor{gaingreen}{\scriptstyle\mathrm{+3.2}}}^{\ddagger}$ & 18.7$\,\rightarrow\,$22.0$_{\textcolor{gaingreen}{\scriptstyle\mathrm{+3.3}}}^{\ddagger}$ \\
NeuroBridge~\cite{zhang2026neurobridge} & AAAI'26 & RN50 & 14.8$\,\rightarrow\,$15.5$_{\textcolor{gaingreen}{\scriptstyle\mathrm{+0.7}}}$ & 19.4$\,\rightarrow\,$21.9$_{\textcolor{gaingreen}{\scriptstyle\mathrm{+2.6}}}^{\ddagger}$ & 20.3$\,\rightarrow\,$21.8$_{\textcolor{gaingreen}{\scriptstyle\mathrm{+1.5}}}^{\ddagger}$ & 26.7$\,\rightarrow\,$32.6$_{\textcolor{gaingreen}{\scriptstyle\mathrm{+5.9}}}^{\ddagger}$ & 16.5$\,\rightarrow\,$17.3$_{\textcolor{gaingreen}{\scriptstyle\mathrm{+0.8}}}$ & 19.1$\,\rightarrow\,$23.1$_{\textcolor{gaingreen}{\scriptstyle\mathrm{+4.0}}}^{\ddagger}$ \\
LVBP~\cite{liu2026lvbp} & AAAI'26 & RN50 & 17.3$\,\rightarrow\,$18.9$_{\textcolor{gaingreen}{\scriptstyle\mathrm{+1.6}}}$ & 27.0$\,\rightarrow\,$28.7$_{\textcolor{gaingreen}{\scriptstyle\mathrm{+1.7}}}^{\ddagger}$ & 24.2$\,\rightarrow\,$27.9$_{\textcolor{gaingreen}{\scriptstyle\mathrm{+3.8}}}^{\ddagger}$ & 39.4$\,\rightarrow\,$43.3$_{\textcolor{gaingreen}{\scriptstyle\mathrm{+3.9}}}^{\ddagger}$ & 20.0$\,\rightarrow\,$22.8$_{\textcolor{gaingreen}{\scriptstyle\mathrm{+2.8}}}^{\ddagger}$ & 30.7$\,\rightarrow\,$33.4$_{\textcolor{gaingreen}{\scriptstyle\mathrm{+2.7}}}^{\ddagger}$ \\
UBP~\cite{wu2025ubp} & CVPR'25 & RN50 & 7.2$\,\rightarrow\,$8.3$_{\textcolor{gaingreen}{\scriptstyle\mathrm{+1.1}}}$ & 7.9$\,\rightarrow\,$8.8$_{\textcolor{gaingreen}{\scriptstyle\mathrm{+0.9}}}$ & 12.8$\,\rightarrow\,$15.8$_{\textcolor{gaingreen}{\scriptstyle\mathrm{+3.1}}}^{\ddagger}$ & 12.7$\,\rightarrow\,$15.7$_{\textcolor{gaingreen}{\scriptstyle\mathrm{+3.0}}}^{\ddagger}$ & 10.0$\,\rightarrow\,$11.4$_{\textcolor{gaingreen}{\scriptstyle\mathrm{+1.4}}}$ & 9.4$\,\rightarrow\,$10.6$_{\textcolor{gaingreen}{\scriptstyle\mathrm{+1.2}}}^{\dagger}$ \\
ATM-S~\cite{li2024atm} & NeurIPS'24 & ViT-H/14 & 6.6$\,\rightarrow\,$10.2$_{\textcolor{gaingreen}{\scriptstyle\mathrm{+3.6}}}^{\ddagger}$ & 7.0$\,\rightarrow\,$8.9$_{\textcolor{gaingreen}{\scriptstyle\mathrm{+1.8}}}$ & $^{*}$17.8$\,\rightarrow\,$22.5$_{\textcolor{gaingreen}{\scriptstyle\mathrm{+4.8}}}^{\ddagger}$ & $^{*}$26.4$\,\rightarrow\,$32.0$_{\textcolor{gaingreen}{\scriptstyle\mathrm{+5.6}}}^{\ddagger}$ & 7.3$\,\rightarrow\,$16.3$_{\textcolor{gaingreen}{\scriptstyle\mathrm{+9.1}}}^{\ddagger}$ & 9.1$\,\rightarrow\,$14.4$_{\textcolor{gaingreen}{\scriptstyle\mathrm{+5.3}}}^{\ddagger}$ \\
\bottomrule
\end{tabular}}%
\ifdim\wd0>\textwidth\resizebox{\textwidth}{!}{\usebox0}\else\usebox0\fi
\providecommand{\captabencoders}{\pending{caption}}
\caption{\captabencoders}
\label{tab:encoders}
\end{table*}
}{\IfFileExists{tables/tab_encoders.tex}{\input{tables/tab_encoders}}{}}%
\vparagraph{Encoders.}
Our baselines are the five most recent published recipes, SATTC~\cite{huang2026sattc} with its ATM backbone, NeuroBridge~\cite{zhang2026neurobridge}, LVBP~\cite{liu2026lvbp}, UBP~\cite{wu2025ubp} and ATM-S~\cite{li2024atm}, each trained towards the CLIP model of its paper and also towards InternViT-6B~\cite{chen2024internvl} and DINOv2-g~\cite{oquab2024dinov2} (\cref{tab:encoders}).
Pooled results use 13 encoders with three seeds each, the five recipes towards their CLIP models, SATTC-ATM, NeuroBridge and UBP towards InternViT-6B, and NICE~\cite{song2024nice}, SATTC's EEGNetV4~\cite{lawhern2018eegnet} and EEG Conformer~\cite{song2023conformer} backbones, the first two also towards InternViT-6B (\supp{A}).
Checkpoints are chosen on held-out training images of the training people, never on the user.
Under each paper's own protocol, 11 of the 13 published THINGS-EEG2 results with released code reproduce within one point, and so do five published THINGS-MEG results (\supp{A}).

\vparagraph{Encoder calibration.}
We compare five ways to calibrate the encoder to the user.
With the 627 labelled images we fit a linear head on the encoder's output, its last layer, low-rank adapters~\cite{hu2022lora} on every layer, or the whole encoder, each with the encoder's contrastive loss and early stopping on a tenth of the images, and with the encoder's batch-norm statistics kept fixed; only the experiment with larger label budgets updates them, as its recipe, fixed in advance, specifies (\supp{B}).
Without labels, Tent~\cite{wang2021tent} adapts the normalisation layers to the recording by minimising entropy.

\vparagraph{Statistics.}
The person is the unit of analysis.
We average seeds, and encoders where results are pooled, within each user, and report the mean over users with a 95\% t-interval in brackets.
Tests are paired over users and Holm-corrected within each family of comparisons.
We call an effect \emph{reliable} when it passes the corrected test and at least nine of ten users agree in sign, \emph{large} when it is reliable and at least 1.5 points, and a \emph{declared null} when at least 95\% of its posterior mass lies within 1.5 points of zero, which marks an effect too small to matter even when its interval excludes zero; any other effect is \emph{undetermined}.
For datasets with other numbers of people the share of people required scales accordingly, and ``for every user'' means all of them.
Every decision rule was fixed in a dated protocol before its experiment ran, and the few exceptions and post hoc analyses are listed in \supp{D}.

\section{Experiments}
\label{sec:results}

\subsection{BrainPC adds to every calibration of the encoder}
\label{sec:fix}

\vparagraph{BrainPC adds on top of every calibration.}
\Cref{tab:calib} calibrates each of the 13 encoders in five ways and scores it with cosine and with BrainPC.
With 627 labels, calibrating the encoder alone gains 0.8 to 2.8 points of top-1, reliably only for full fine-tuning, while BrainPC alone gains 2.0 points without any label (side by side, not tested against each other).
BrainPC adds 2.5 to 2.7 points on top of a linear head, the last layer, low-rank adapters and full fine-tuning, for every user, and 2.3 points even on top of fine-tuning tuned on the test data itself, an upper bound for fine-tuning.
Tent~\cite{wang2021tent}, the one calibration without labels, lowers top-1, and BrainPC still adds 3.5 points on top of it (\supp{B}).
In relative terms it raises top-1 by 17\% without calibration and by 17 to 21\% on each 627-label calibration chosen without test data.
Its gain does not shrink with calibration.

\vparagraph{More labels make it worth more.}
If BrainPC only patched an encoder that had seen too few labels, its gain would shrink as the labels grow.
It grows instead, from 1.8 points of top-1 without labels and 3.6 with 627 to 8.5 with all 15,713, on the four encoders of \cref{fig:teaser}a, so that with BrainPC half of the labels beat all of them without it, by 3.84 points [2.45, 5.23] for every user.

\subsection{BrainPC holds across encoders, image models and modalities}
\label{sec:holds}
\begin{figure*}[t]
  \centering
  \IfFileExists{figures/fig3_why_manim.png}{\includegraphics[width=0.96\textwidth]{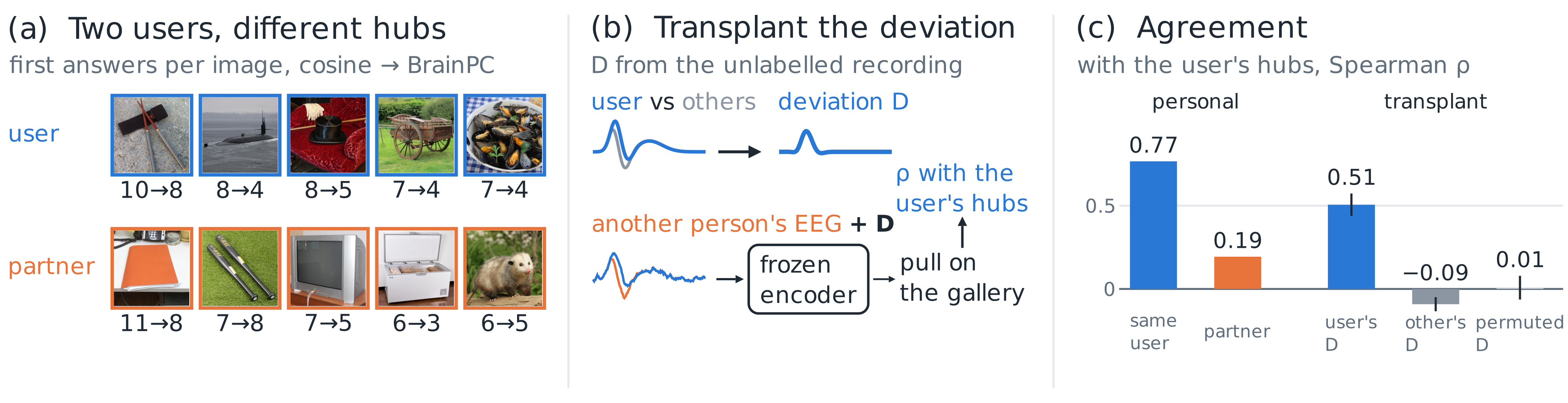}}{\fbox{\parbox[c][1.7in]{0.97\textwidth}{\centering\pending{figure why}}}}
  \caption{\textbf{A new user's hubs are partly the user's own, and they come from the user's responses.}
  (a)~The five gallery images with the most first answers from two users of LVBP fine-tuned on 627 labels (the most accurate encoder under cosine), cosine $\rightarrow$ BrainPC; no image is a hub for both.
  (b)~The user's deviation from others, measured on the recording, is added to another person's EEG (schematic waveforms) and the frozen encoder's pull (\cref{eq:score}) compared with the user's hubs.
  (c)~Spearman agreement of the user's hub profile, minus the training people's mean, with the same user's other sessions or a partner (means over 13 encoders), and with the pull from the user's deviation, another person's, or the user's with permuted channels (means, 95\% intervals over people).}
  \label{fig:why}
\end{figure*}

\vparagraph{Every recent encoder and image model gains.}
\Cref{tab:encoders} applies BrainPC to the five most recent published encoders, each trained towards the CLIP model of its paper, InternViT-6B and DINOv2-g (\cref{fig:teaser}c).
Top-1 and top-5 rise in all 60 cells, before and after fine-tuning (top-5 in \supp{A}); the gain is large in 47 of them, reliable in one more, and positive but not reliable in 12, the smallest being 0.73 points of top-1 for NeuroBridge with its CLIP model, while the median top-1 gain is 2.89 points.
It reaches 9.07 points of top-1 for ATM-S towards DINOv2-g, which more than doubles that encoder's accuracy, and 5.85 points for NeuroBridge towards InternViT-6B once fine-tuned.
Each of the 13 pooled encoders also gains on its own, with and without fine-tuning (\supp{A}).
On a gallery of 1,854 images it still adds 0.69 points of top-1 without calibration and 0.85 after fine-tuning, reliably, and on 200 images it raises recall at every rank from 1 to 20 for every user (\supp{E}).

\IfFileExists{tables/tab_fmri.tex}{\begin{table}[t]
\centering
\footnotesize
\setlength{\tabcolsep}{3pt}
\sbox0{%
\begin{tabular}{@{}lccc@{}}
\toprule
Encoder & top-1 & top-5 & \scriptsize\begin{tabular}[b]{@{}c@{}}user's bank\\minus others'\end{tabular} \\
\midrule
MLP & 9.5$\,\rightarrow\,$11.1$_{\textcolor{gaingreen}{\scriptstyle\mathrm{+1.6}}}^{\ddagger}$ & 30.2$\,\rightarrow\,$32.2$_{\textcolor{gaingreen}{\scriptstyle\mathrm{+2.0}}}^{\ddagger}$ & \textcolor{gaingreen}{+1.1}$^{\dagger}$ \\  %
CNN & 11.0$\,\rightarrow\,$12.7$_{\textcolor{gaingreen}{\scriptstyle\mathrm{+1.6}}}^{\ddagger}$ & 32.8$\,\rightarrow\,$36.4$_{\textcolor{gaingreen}{\scriptstyle\mathrm{+3.6}}}^{\ddagger}$ & \textcolor{gaingreen}{+1.4}$^{\dagger}$ \\  %
MLP + labelled head & 14.9$\,\rightarrow\,$16.8$_{\textcolor{gaingreen}{\scriptstyle\mathrm{+1.9}}}^{\ddagger}$ & 42.3$\,\rightarrow\,$44.9$_{\textcolor{gaingreen}{\scriptstyle\mathrm{+2.6}}}^{\ddagger}$ & \textcolor{gaingreen}{+0.9}$^{\dagger}$ \\  %
CNN + labelled head & 15.9$\,\rightarrow\,$17.9$_{\textcolor{gaingreen}{\scriptstyle\mathrm{+2.0}}}^{\ddagger}$ & 44.2$\,\rightarrow\,$46.6$_{\textcolor{gaingreen}{\scriptstyle\mathrm{+2.4}}}^{\ddagger}$ & \textcolor{gaingreen}{+1.0}$^{\dagger}$ \\  %
ZEBRA~\cite{wang2025zebra} & 29.7$\,\rightarrow\,$31.5$_{\textcolor{gaingreen}{\scriptstyle\mathrm{+1.8}}}^{\ddagger}$ & 56.0$\,\rightarrow\,$57.9$_{\textcolor{gaingreen}{\scriptstyle\mathrm{+1.8}}}^{\ddagger}$ & \textcolor{gaingreen}{+1.1}$^{\dagger}$ \\  %
\bottomrule
\end{tabular}}%
\ifdim\wd0>\columnwidth\resizebox{\columnwidth}{!}{\usebox0}\else\usebox0\fi
\providecommand{\captabfmri}{\pending{caption}}
\caption{\captabfmri}
\label{tab:fmri}
\end{table}
}{}%
\vparagraph{So does fMRI.}
On NSD~\cite{allen2022nsd}, with 1,000 unlabelled responses of each person as the bank, BrainPC raises top-1 and top-5 for all eight people on every encoder of \cref{tab:fmri}, including the published ZEBRA~\cite{wang2025zebra} (\supp{H}).
There the user's bank also beats an equally large bank of the training people's responses on every encoder (\cref{tab:fmri}) and, after a labelled head, all 7,000 of them by 0.80 and 0.93 points, for all eight people, so on fMRI the user's advantage survives calibration.

\subsection{Why the user's responses make the better bank}
\label{sec:why}

\vparagraph{Calibrating the encoder does not spread the errors.}\label{sec:observe}
On four encoders the ten most frequent wrong answers take 44.3\% of a user's errors without labels, where errors spread at random would give them 18.7\%, and 47.9 to 48.4\% after fine-tuning on 627 to 15,713 labelled images, partly because fewer errors concentrate more by chance (\cref{fig:teaser}b).
BrainPC lowers the concentration of errors by 6.8 to 9.0 points at every label budget, for every user, and on all 13 encoders the share of answers going to the ten most-retrieved images from 48.8\% to 38.3\%, and from 48.1\% to 37.5\% after fine-tuning on 627 labels.

\vparagraph{Part of the hubs belong to the user.}
Retraining each encoder with two people held out separates the user from the encoder.
After the training people's mean is removed, a user's hub profile agrees with the same user's other test sessions far better than with an equally unseen partner, by 0.57 in Spearman correlation [0.45, 0.69], on each of 13 encoders (\cref{fig:why}a and c).
Much of this personal profile survives fine-tuning on 627 labelled images, 0.68 of the way from the agreement between two users to that between two seeds of the uncalibrated encoder (0.64 to 0.72, \supp{E}).

\vparagraph{They come from the user's responses.}
The user's recorded responses predict which gallery images become their hubs (Spearman 0.57), although the recording holds none of the test images, while the image embeddings of the recorded pictures barely do (0.08, \supp{F}).
Adding the user's deviation, their mean response minus other people's, to other people's EEG reproduces the user's hub profile in the pull of \cref{eq:score} (0.51 [0.44, 0.57], on each of 13 encoders), whereas another person's deviation of the same size does not, and the user's deviation with its channels permuted gives 0.01 (\cref{fig:why}b and c).

\vparagraph{So hubness corrections gain more from the user's bank.}
NNN, QB-Norm, AS-norm, centring, DBNorm~\cite{wang2023dbnorm} and DBSN~\cite{pan2025dbsn} normally take banks of training data, which here means the training people's responses.
With the user's recording as the bank instead, although it is about nine times smaller, they gain more in 11 of the 14 cases of correction and modality, reliably and by 0.85 to 1.49 points of top-1, which roughly doubles the gain of NNN on EEG encoders without calibration, from 1.09 to 2.20 points with the whole recording (\cref{tab:banks}), and the recording leads on 9 to 11 of the 13 EEG encoders and on all five fMRI encoders.
\IfFileExists{tables/tab_banks_v2.tex}{\begin{table}[t]
\centering
\footnotesize
\setlength{\tabcolsep}{2.4pt}
\sbox0{%
\begin{tabular}{@{}lccc@{\hspace{6pt}}ccc@{}}
\toprule
 & \multicolumn{3}{c}{EEG, 13 encoders} & \multicolumn{3}{c}{fMRI, 5 encoders} \\
\cmidrule(lr){2-4}\cmidrule(l){5-7}
Correction & \scriptsize\begin{tabular}[b]{@{}c@{}}paper's\\bank\end{tabular} & \scriptsize\begin{tabular}[b]{@{}c@{}}user's\\bank\end{tabular} & \scriptsize difference & \scriptsize\begin{tabular}[b]{@{}c@{}}paper's\\bank\end{tabular} & \scriptsize\begin{tabular}[b]{@{}c@{}}user's\\bank\end{tabular} & \scriptsize difference \\
\midrule
NNN & \textcolor{gaingreen}{+1.1}$^{\dagger}$ & \textcolor{gaingreen}{+2.2}$^{\ddagger}$ & \textcolor{gaingreen}{\textbf{+1.1}}$^{\dagger}$ & \textcolor{gaingreen}{+0.7}$^{\dagger}$ & \textcolor{gaingreen}{+1.8}$^{\ddagger}$ & \textcolor{gaingreen}{\textbf{+1.1}}$^{\dagger}$ \\
QB-Norm (IS) & \textcolor{gaingreen}{+1.2}$^{\dagger}$ & \textcolor{gaingreen}{+2.7}$^{\ddagger}$ & \textcolor{gaingreen}{\textbf{+1.5}}$^{\dagger}$ & \textcolor{gaingreen}{+0.8}$^{\dagger}$ & \textcolor{gaingreen}{+1.6}$^{\ddagger}$ & \textcolor{gaingreen}{\textbf{+0.9}}$^{\dagger}$ \\
QB-Norm (DIS) & \textcolor{gaingreen}{+1.2}$^{\dagger}$ & \textcolor{gaingreen}{+2.6}$^{\ddagger}$ & \textcolor{gaingreen}{\textbf{+1.4}}$^{\dagger}$ & \textcolor{gaingreen}{+0.8}$^{\dagger}$ & \textcolor{gaingreen}{+1.6}$^{\ddagger}$ & \textcolor{gaingreen}{\textbf{+0.8}}$^{\dagger}$ \\
AS-norm & \textcolor{gaingreen}{+0.7} & \textcolor{gaingreen}{+1.4} & \textcolor{gaingreen}{+0.8} & \textcolor{gaingreen}{+0.2} & \textcolor{gaingreen}{+1.3}$^{\dagger}$ & \textcolor{gaingreen}{\textbf{+1.1}}$^{\dagger}$ \\
centring & \textcolor{gainred}{$-$0.1} & \textcolor{gaingreen}{+1.2} & \textcolor{gaingreen}{\textbf{+1.3}}$^{\dagger}$ & \textcolor{gainred}{$-$0.3}$^{\dagger}$ & \textcolor{gainred}{$-$0.2}$^{\dagger}$ & 0.0 \\
DBNorm$^{\S}$ & \textcolor{gaingreen}{+1.1}$^{\dagger}$ & \textcolor{gaingreen}{+2.5}$^{\ddagger}$ & \textcolor{gaingreen}{\textbf{+1.4}}$^{\dagger}$ & \textcolor{gaingreen}{+0.5}$^{\dagger}$ & \textcolor{gaingreen}{+1.7}$^{\ddagger}$ & \textcolor{gaingreen}{\textbf{+1.3}}$^{\dagger}$ \\
DBSN$^{\S}$ & \textcolor{gaingreen}{+1.0}$^{\dagger}$ & \textcolor{gaingreen}{+2.2}$^{\ddagger}$ & \textcolor{gaingreen}{+1.2} & \textcolor{gaingreen}{+0.5} & \textcolor{gaingreen}{+1.4}$^{\dagger}$ & \textcolor{gaingreen}{\textbf{+0.9}}$^{\dagger}$ \\
\bottomrule
\end{tabular}}%
\ifdim\wd0>\columnwidth\resizebox{\columnwidth}{!}{\usebox0}\else\usebox0\fi
\providecommand{\captabbanks}{\pending{caption}}
\caption{\captabbanks}
\label{tab:banks}
\end{table}
}{\IfFileExists{tables/tab_banks.tex}{\input{tables/tab_banks}}{}}%
The exceptions are AS-norm and DBSN on EEG, ahead but not reliably (\cref{tab:banks}), and centring on fMRI, which helps with neither bank; with mutual proximity and CSLS the recording's lead of 0.65 and 0.81 points is a declared null (\supp{C}).

\vparagraph{What the recording supplies is the user's location.}
At equal size the user's recording is the better bank on every calibration of \cref{tab:calib}, ahead of 200 of other people's responses to the same images by 1.3 to 1.5 points for every user.
Against the 200-image bank of \cref{tab:calib}, all 1,800 of those responses, nine times as many, gain 0.93 points less than the recording without encoder calibration, not reliably (with the whole 827-image recording, \cref{tab:banks} gives a reliable 1.1), and about as much after each labelled calibration (0.34 to 0.59 less, declared nulls).
Centring the queries on the user's mean, which takes $p$ in \cref{eq:score} as the mean over the whole bank, gains as much as BrainPC without encoder calibration when its strength is tuned on the test data (0.74 points more, a declared null), but after full fine-tuning BrainPC leads the best such centring by 1.28 points [0.33, 2.22], so there the neighbourhoods within the bank matter.
Other people's responses moved to the mean of the user's recording serve as well as the user's own, 0.13 points less without calibration and 0.02 less after a linear head, both declared nulls, so what the recording supplies is the user's location, the deviation whose transplant reproduces the user's hubs (\cref{fig:why}b), while any bank supplies the neighbourhoods that centring lacks.
BrainPC also adds 1.81 points on top of Riemannian re-centring of the input~\cite{zanini2018riemannian} without calibration and 3.14 after fine-tuning, both large.
CSLS, whose bank is the test queries themselves, gains 4.3 points on the benchmark's balanced test block against 1.8 with the recording, a lead that \cref{sec:batch} shows depends on the batch (\supp{G}).

\vparagraph{Averaging turns the pull into a systematic error.}
A query averages 40 presentations, which removes noise that changes between presentations but keeps whatever is constant, the pull included.
Of the queries a user gets wrong in two disjoint sets of repetitions, the share that return the same wrong image rises from 2.8\% with single presentations to 26.1\% with 20 averaged (\supp{E}), and BrainPC's gain rises with it, from nothing at one presentation to 2.01 points at 40, and 2.48 after fine-tuning (\cref{fig:data}b).

\subsection{How much data, and when a batch correction does better}
\label{sec:batch}

\begin{figure}[t]
  \centering
  \IfFileExists{figures/fig3_data.pdf}{\includegraphics[width=0.93\columnwidth]{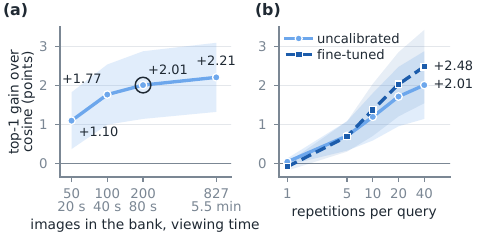}}{\IfFileExists{figures/fig_labels.pdf}{\includegraphics[width=0.6\columnwidth]{figures/fig_labels.pdf}}{\fbox{\parbox[c][1.3in]{0.95\columnwidth}{\centering\pending{figure data}}}}}
  \caption{\textbf{A short recording suffices, and the gain grows with the repetitions averaged per query.}
  (a)~\emph{Recorded images.} BrainPC's top-1 gain against the images in the bank and their viewing time, 13 uncalibrated encoders; the whitening always uses the whole recording, the 50 and 100 image points average five draws, and the circle marks the bank used throughout.
  (b)~\emph{Repetitions per query.} The same gain against the repetitions averaged per query, uncalibrated and after full fine-tuning on 627 labels; the benchmark averages 80 and we use 40.
  Means and 95\% intervals over ten users.}
  \label{fig:data}
\end{figure}

\vparagraph{A hundred recorded images capture most of the gain.}
With 50 recorded images as the bank BrainPC gains 1.10 points of top-1, with 100, about 40 seconds of viewing, 1.77, and with 200 already 2.01, while the whole 827-image recording adds only 0.2 more (\cref{fig:data}a).

\vparagraph{BrainPC holds on any batch; transductive corrections lead on balanced or well-averaged ones.}
Over batches of 200 queries that range from balanced, as in the benchmark, to strongly skewed (Zipf exponents up to 1.25), with queries averaging 10, 20 or 40 repetitions, the best transductive correction, chosen per setting on the test data, leads BrainPC in 11 of the 15 settings, by 1.00 to 5.20 points, the most on the benchmark's own balanced block with 40 repetitions [3.81, 6.59], and by 2.93 to 6.64 after fine-tuning at 40 repetitions.
The transductive corrections are QB-Norm and its dynamic form with the batch as bank~\cite{bogolin2022qbnorm}, CSLS on the batch~\cite{conneau2018word}, SATTC~\cite{huang2026sattc} and LAME~\cite{boudiaf2022lame}; SATTC, with its components and settings chosen on the training people (its whitening mostly off, since our input is already whitened per user), leads BrainPC by 1.62 points [1.01, 2.23] on that block, and by 3.22 [2.18, 4.25] with all three of its components on.
BrainPC never sees the batch, so it corrects the first query already, and its gain moves by at most 0.2 points as the batch skews at each number of repetitions and is reliable in all 15 settings, whereas each transductive correction is null or negative in at least one; on the two most skewed batches with 10 or 20 repetitions BrainPC ties the best of them or leads by up to 1.01 points, and leads SATTC by 1.68 to 2.01 with its chosen settings or all three components on, and by more with its released settings (\supp{G}).
The transductive lead also needs a batch, at least 20 queries before it is reliable on balanced batches with 40 repetitions and 50 with 10, while on the two most skewed batches with 10 or 20 repetitions no batch of up to 200 queries gives it a reliable lead; tuned on the test data, though, they match BrainPC even on batches of 5 or 10 queries.
Sinkhorn decoding of the batch, our own analysis and not a published correction, is in \supp{G}, where its unbalanced variant ties BrainPC on the most skewed batches.

\vparagraph{A batch is a bank of the user's own responses.}
A correction fitted on the batch penalises each image by how often the batch queries it, so on skewed batches it falls hardest on the images a user views most, whereas ours is fixed before use; fed the user's recording instead of the batch, SATTC's components tie BrainPC, and QB-Norm's normalisation over the batch cancels any penalty fixed per image, so the two cannot be stacked.
Its bank is the user's own test responses, which fits our account (\cref{sec:why}).
BrainPC can draw on such responses without waiting for a batch by adding each past query to the bank, which raises its gain on every batch with 40 repetitions and lowers it on the most skewed batches with 10 or 20, while past queries alone trail the recording over a user's first ten queries (\supp{G}).
On NSD, where queries average three trials and the recording takes about four scan sessions, corrections fitted on a balanced batch gain as much as BrainPC, but on the two most skewed batches, where a repeated image is the same three-trial query, it leads the best of them, by up to 0.81 points with all eight people ahead (\supp{G}).

\vparagraph{What to record.}\label{sec:recipe}
Record the user without labels before use, about 5.5 minutes for 827 images shown twice, fit the whitening on all of it, and use 200 of the images, about 80 seconds of viewing, as the bank.
With queries averaging 40 repetitions, expect about two points on an uncalibrated encoder and more after fine-tuning.
Its gain is already reliable with queries averaging five repetitions, 0.70 points without calibration and 0.69 after fine-tuning (\cref{fig:data}b).
Add the user's past queries to the bank when they view many different images, which helps on EEG and adds little on fMRI (\supp{G}), and expect less from a single-presentation recording or a low-cost headset.
Prefer a transductive correction once a few dozen well-averaged, not strongly skewed queries are at hand, which on fMRI saves the recording.

\section{Limitations and conclusion}
\label{sec:conclusion}

\vparagraph{Limitations.}
BrainPC corrects a pull that averaging exposes, so it needs queries averaged over repeated presentations and gains nothing from single presentations.
On the 5\% of queries whose right answer is one of the user's hubs it lowers top-1, while on the rest it raises it (\supp{E}).
Why the gain grows with the labels remains open, and at smaller budgets the recording does not replace three or four times as many labels, 2,000 labels with BrainPC trailing 8,000 without it by 3.28 points and 627 trailing 2,000 by 2.21 (\supp{B}).
Our batch comparison picks the best transductive correction per batch on the test data, its skewed batches repeat identical queries at 40 repetitions on EEG and always on NSD, SATTC is not run on NSD, neither family is compared on queries of fewer than 10 repetitions, and the comparison is top-1 only.
With a single-presentation recording or a low-cost headset the gain is no longer specific to the user, and on Alljoined-1.6M a labelled head lowers top-1 and the recording adds no reliable gain on top of it.
On EEG, other people's responses, nine times as many as the user's, gain about as much once the encoder is calibrated (\cref{sec:why}) and predict the user's hubs almost as well even without calibration, the user's own leading by 0.08 in Spearman correlation [0.01, 0.14].
On NSD and THINGS-MEG the recording shares sessions with the test images, and THINGS-MEG has four people.

\vparagraph{Conclusion.}
A new user's wrong answers survive calibration of the encoder because part of them come from the user's own pull on the gallery, a pull that averaging makes systematic and that a short unlabelled recording can measure before use.
Calibrating the gallery with that recording adds to every encoder calibration we test, the more so the more labels the encoder has seen, and works from the first query.
The same structure, one encoder serving many people who each pull it towards a fixed gallery, may arise wherever physiological or medical signals are matched to images, which we have not tested.
When you calibrate a brain encoder to a new person, calibrate the gallery too.

\label{endofmain}
\section*{LLM Usage Statement}
The authors chose the research questions, the analyses and the claims of this paper, and take full responsibility for its content.
We used Claude (Anthropic) as an assistant under our direction, for analysis code that it also ran on our cluster, for drafts of text, figures and decision rules that we reviewed and revised, for reviewer-style feedback, and to check numbers and references against their sources.
It generated no data, and every result comes from code run on the recorded datasets.

{
  \small
  \bibliographystyle{ieeenat_fullname}
  \bibliography{references}
}

\clearpage
\appendix
\setcounter{table}{0}\setcounter{figure}{0}\setcounter{equation}{0}
\renewcommand{\thetable}{S\arabic{table}}
\renewcommand{\thefigure}{S\arabic{figure}}
\renewcommand{\theequation}{S\arabic{equation}}
\renewcommand{\theHtable}{S\arabic{table}}      %
\renewcommand{\theHfigure}{S\arabic{figure}}
\renewcommand{\theHequation}{S\arabic{equation}}
\twocolumn[\centering\Large\textbf{Appendix}\\\vspace{1.0em}]
\section*{Overview}
Sections A to H back the pointers of the main paper, listed in \cref{tab:map}.
A and B give the encoders, the reproductions of published results and the calibration recipes; C writes each hubness correction as implemented and shows how NNN is chosen without the user; D gives the statistics and every exception to the protocols; E and F show that errors still go to hubs after calibration and that part of each user's hubs comes from the user's own responses; G compares BrainPC with corrections fitted on the test batch; H reports the other datasets.
All numbers follow the main paper's setting (\Msec{sec:setup}) and statistics (\cref{sec:sD}) unless stated, and where the data qualify a number or a label of the main paper, the section that backs it gives the exact value.

\begin{table}[t]
\centering
\footnotesize
\setlength{\tabcolsep}{2pt}
\begin{tabular}{@{}p{0.2\columnwidth}p{0.68\columnwidth}c@{}}
\toprule
Main text & What is answered & App. \\
\midrule
Sec.~3 & the five other corrections, in the form of Eq.~1 where they have one; NNN chosen for 10 of 10 users and 12 of 13 encoders & \ref{sec:sC} \\
Sec.~4 & the 13 pooled encoders; reproductions under each paper's protocol & \ref{sec:sA} \\
Sec.~4 & calibration recipes, batch-norm statistics & \ref{sec:sB} \\
Sec.~4 & exceptions to the protocols and post hoc analyses & \ref{sec:sD} \\
Sec.~5.1 & Tent, and BrainPC on top of it & \ref{sec:sB} \\
Tab.~2, Sec.~5.2 & top-5 of every cell; each of the 13 encoders on its own; training changes for two encoders & \ref{sec:sA} \\
Sec.~5.2 & the 1,854-image gallery; recall at every rank & \ref{sec:sE} \\
Sec.~5.2 & NSD details & \ref{sec:sH} \\
Secs.~1, 5.3 & errors still going to hubs after calibration; persistence of personal hubs; averaging and repeated wrong answers & \ref{sec:sE} \\
Sec.~5.3 & the recording against the pictures as predictor of hubs & \ref{sec:sF} \\
Tab.~4, Sec.~5.3 & mutual proximity and CSLS; DBNorm and DBSN & \ref{sec:sC} \\
Secs.~5.3, 5.4 & CSLS on the test batch; SATTC; Sinkhorn decoding; past queries; NSD batches & \ref{sec:sG} \\
Sec.~6 & single-presentation recordings, a low-cost headset, THINGS-MEG & \ref{sec:sH} \\
Sec.~6 & other people's responses as bank once the encoder is calibrated & \ref{sec:sF} \\
Sec.~6 & hub queries lowered & \ref{sec:sE} \\
Sec.~6 & small label budgets & \ref{sec:sB} \\
Sec.~6 & caveats of the batch comparison & \ref{sec:sG} \\
\bottomrule
\end{tabular}
\caption{\textbf{Where each pointer of the main paper is answered.}}
\label{tab:map}
\end{table}

\vparagraph{Ethics.}
We use five public datasets and record no new data.
THINGS-EEG2 was recorded with written informed consent under procedures approved by the ethics committee of the Department of Education and Psychology at Freie Universit\"at Berlin~\cite{gifford2022thingseeg2}, THINGS-EEG1 with informed consent and the approval of the University of Sydney ethics committee~\cite{grootswagers2022thingseeg1}, and THINGS-MEG with informed consent under NIH Institutional Review Board protocol 93-M-0170~\cite{hebart2023thingsmeg}.
Alljoined-1.6M was recorded with written informed consent, including consent to the use of the data~\cite{xu2025alljoined16m}.
NSD was collected with written informed consent under a protocol approved by the University of Minnesota Institutional Review Board~\cite{allen2022nsd}.

\FloatBarrier
\section{Encoders, protocol and reproductions}
\label{sec:sA}
\begin{table}[t]
\centering
\footnotesize
\setlength{\tabcolsep}{3.2pt}
\begin{tabular}{@{}lcc@{}}
\toprule
Published result, top-1 & \scriptsize published & \scriptsize ours \\
\midrule
\multicolumn{3}{@{}l}{\emph{THINGS-EEG2}} \\
NICE~\cite{song2024nice} & \phantom{0}6.2 & \phantom{0}5.8 \\
ATM-S~\cite{li2024atm} & \phantom{0}8.2 & \phantom{0}7.9 \\
UBP~\cite{wu2025ubp}, without its blur prior & \phantom{0}8.5 & \phantom{0}8.9 \\
UBP, full method & 12.4 & 11.5 \\
NeuroBridge~\cite{zhang2026neurobridge} & 19.0 & 19.6 \\
LVBP~\cite{liu2026lvbp}, released logs & 20.0 & 20.1 \\
HyFI~\cite{jo2026hyfi} & 15.1 & 14.8 \\
SAMGA~\cite{jiang2026samga}, arXiv preprint & 34.4 & 33.9 \\
SATTC~\cite{huang2026sattc}, EEGNetV4 backbone & \phantom{0}5.4 & \phantom{0}5.4 \\
SATTC, EEG Conformer backbone & \phantom{0}2.5 & \phantom{0}3.1 \\
SATTC, ShallowFBCSP backbone & \phantom{0}3.5 & \phantom{0}2.7 \\
SATTC, ATM backbone & \phantom{0}9.2 & \ls{\phantom{0}6.8} \\
SATTC, calibrated (its main result) & 14.8 & \ls{12.9} \\
\addlinespace[2pt]
\multicolumn{3}{@{}l}{\emph{THINGS-MEG}} \\
UBP & \phantom{0}2.2 & \phantom{0}2.1 \\
LVBP & \phantom{0}5.3 & \phantom{0}4.8 \\
NeuroBridge & \phantom{0}3.4 & \phantom{0}3.2 \\
HyFI & \phantom{0}3.2 & \phantom{0}3.2 \\
DMSA~\cite{du2026shallowalignment} & \phantom{0}3.7 & \phantom{0}3.7 \\
\bottomrule
\end{tabular}
\caption{\textbf{Our runs land within one point of 16 of the 18 published results; both misses are SATTC rows.} Top-1 under each paper's own protocol with its released code (gallery, checkpoint rule and averaging as in that code); red, more than one point below. LVBP's THINGS-EEG2 row compares with the mean of its released logs.}
\label{tab:sA-repro}
\end{table}
\begin{table*}[t]
\centering
\footnotesize
\setlength{\tabcolsep}{3.2pt}
\sbox0{%
\begin{tabular}{@{}llcc@{\hspace{10pt}}cc@{}}
\toprule
 & & \multicolumn{2}{c}{no calibration} & \multicolumn{2}{c}{full fine-tuning on 627 labels} \\
\cmidrule(lr){3-4}\cmidrule(l){5-6}
Encoder & CLIP model & top-1 & top-5 & top-1 & top-5 \\
\midrule
\multicolumn{6}{@{}l}{\textit{Towards the CLIP model of the encoder's paper}} \\
SATTC-ATM~\cite{huang2026sattc} & ViT-H/14 & 10.9$\,\rightarrow\,$12.5$_{\textcolor{gaingreen}{\scriptstyle\mathrm{+1.7}}}$ & 29.8$\,\rightarrow\,$33.5$_{\textcolor{gaingreen}{\scriptstyle\mathrm{+3.7}}}$ & 13.7$\,\rightarrow\,$15.2$_{\textcolor{gaingreen}{\scriptstyle\mathrm{+1.5}}}$ & 35.1$\,\rightarrow\,$38.5$_{\textcolor{gaingreen}{\scriptstyle\mathrm{+3.3}}}$ \\
NeuroBridge~\cite{zhang2026neurobridge} & RN50 & 14.8$\,\rightarrow\,$15.5$_{\textcolor{gaingreen}{\scriptstyle\mathrm{+0.7}}}$ & 40.0$\,\rightarrow\,$40.7$_{\textcolor{gaingreen}{\scriptstyle\mathrm{+0.7}}}$ & 19.4$\,\rightarrow\,$21.9$_{\textcolor{gaingreen}{\scriptstyle\mathrm{+2.6}}}$ & 47.4$\,\rightarrow\,$51.2$_{\textcolor{gaingreen}{\scriptstyle\mathrm{+3.8}}}$ \\
LVBP~\cite{liu2026lvbp} & RN50 & 17.3$\,\rightarrow\,$18.9$_{\textcolor{gaingreen}{\scriptstyle\mathrm{+1.6}}}$ & 43.8$\,\rightarrow\,$46.3$_{\textcolor{gaingreen}{\scriptstyle\mathrm{+2.5}}}$ & 27.0$\,\rightarrow\,$28.7$_{\textcolor{gaingreen}{\scriptstyle\mathrm{+1.7}}}$ & 58.3$\,\rightarrow\,$60.9$_{\textcolor{gaingreen}{\scriptstyle\mathrm{+2.5}}}$ \\
UBP~\cite{wu2025ubp} & RN50 & 7.2$\,\rightarrow\,$8.3$_{\textcolor{gaingreen}{\scriptstyle\mathrm{+1.1}}}$ & 23.8$\,\rightarrow\,$25.6$_{\textcolor{gaingreen}{\scriptstyle\mathrm{+1.8}}}$ & 7.9$\,\rightarrow\,$8.8$_{\textcolor{gaingreen}{\scriptstyle\mathrm{+0.9}}}$ & 24.5$\,\rightarrow\,$26.0$_{\textcolor{gaingreen}{\scriptstyle\mathrm{+1.5}}}$ \\
ATM-S~\cite{li2024atm} & ViT-H/14 & 6.6$\,\rightarrow\,$10.2$_{\textcolor{gaingreen}{\scriptstyle\mathrm{+3.6}}}$ & 21.1$\,\rightarrow\,$28.2$_{\textcolor{gaingreen}{\scriptstyle\mathrm{+7.2}}}$ & 7.0$\,\rightarrow\,$8.9$_{\textcolor{gaingreen}{\scriptstyle\mathrm{+1.8}}}$ & 21.3$\,\rightarrow\,$25.0$_{\textcolor{gaingreen}{\scriptstyle\mathrm{+3.7}}}$ \\
NICE~\cite{song2024nice} & ViT-L/14 & 7.8$\,\rightarrow\,$8.6$_{\textcolor{gaingreen}{\scriptstyle\mathrm{+0.8}}}$ & 23.9$\,\rightarrow\,$24.9$_{\textcolor{gaingreen}{\scriptstyle\mathrm{+1.0}}}$ & 8.3$\,\rightarrow\,$9.1$_{\textcolor{gaingreen}{\scriptstyle\mathrm{+0.8}}}$ & 24.6$\,\rightarrow\,$27.1$_{\textcolor{gaingreen}{\scriptstyle\mathrm{+2.4}}}$ \\
EEGNetV4 & ViT-H/14 & 7.9$\,\rightarrow\,$9.1$_{\textcolor{gaingreen}{\scriptstyle\mathrm{+1.2}}}$ & 23.4$\,\rightarrow\,$26.3$_{\textcolor{gaingreen}{\scriptstyle\mathrm{+2.9}}}$ & 8.0$\,\rightarrow\,$9.6$_{\textcolor{gaingreen}{\scriptstyle\mathrm{+1.6}}}$ & 24.2$\,\rightarrow\,$27.7$_{\textcolor{gaingreen}{\scriptstyle\mathrm{+3.5}}}$ \\
EEG Conformer & ViT-H/14 & 4.3$\,\rightarrow\,$5.7$_{\textcolor{gaingreen}{\scriptstyle\mathrm{+1.4}}}$ & 15.9$\,\rightarrow\,$17.6$_{\textcolor{gaingreen}{\scriptstyle\mathrm{+1.7}}}$ & 3.7$\,\rightarrow\,$5.0$_{\textcolor{gaingreen}{\scriptstyle\mathrm{+1.3}}}$ & 15.2$\,\rightarrow\,$16.6$_{\textcolor{gaingreen}{\scriptstyle\mathrm{+1.4}}}$ \\
\addlinespace[2pt]
\multicolumn{6}{@{}l}{\textit{Towards InternViT-6B}} \\
SATTC-ATM &  & 16.6$\,\rightarrow\,$19.9$_{\textcolor{gaingreen}{\scriptstyle\mathrm{+3.3}}}$ & 41.0$\,\rightarrow\,$45.9$_{\textcolor{gaingreen}{\scriptstyle\mathrm{+4.9}}}$ & 22.0$\,\rightarrow\,$25.0$_{\textcolor{gaingreen}{\scriptstyle\mathrm{+3.0}}}$ & 50.0$\,\rightarrow\,$52.6$_{\textcolor{gaingreen}{\scriptstyle\mathrm{+2.6}}}$ \\
NeuroBridge &  & 20.3$\,\rightarrow\,$21.8$_{\textcolor{gaingreen}{\scriptstyle\mathrm{+1.5}}}$ & 49.8$\,\rightarrow\,$51.3$_{\textcolor{gaingreen}{\scriptstyle\mathrm{+1.5}}}$ & 26.7$\,\rightarrow\,$32.6$_{\textcolor{gaingreen}{\scriptstyle\mathrm{+5.9}}}$ & 58.6$\,\rightarrow\,$65.6$_{\textcolor{gaingreen}{\scriptstyle\mathrm{+7.0}}}$ \\
UBP &  & 12.8$\,\rightarrow\,$15.8$_{\textcolor{gaingreen}{\scriptstyle\mathrm{+3.1}}}$ & 35.2$\,\rightarrow\,$40.8$_{\textcolor{gaingreen}{\scriptstyle\mathrm{+5.6}}}$ & 12.7$\,\rightarrow\,$15.7$_{\textcolor{gaingreen}{\scriptstyle\mathrm{+3.0}}}$ & 35.5$\,\rightarrow\,$40.8$_{\textcolor{gaingreen}{\scriptstyle\mathrm{+5.3}}}$ \\
NICE &  & 14.8$\,\rightarrow\,$16.3$_{\textcolor{gaingreen}{\scriptstyle\mathrm{+1.5}}}$ & 38.6$\,\rightarrow\,$40.6$_{\textcolor{gaingreen}{\scriptstyle\mathrm{+2.0}}}$ & 17.1$\,\rightarrow\,$19.8$_{\textcolor{gaingreen}{\scriptstyle\mathrm{+2.6}}}$ & 43.3$\,\rightarrow\,$47.0$_{\textcolor{gaingreen}{\scriptstyle\mathrm{+3.7}}}$ \\
EEGNetV4 &  & 13.5$\,\rightarrow\,$18.2$_{\textcolor{gaingreen}{\scriptstyle\mathrm{+4.7}}}$ & 38.3$\,\rightarrow\,$45.5$_{\textcolor{gaingreen}{\scriptstyle\mathrm{+7.2}}}$ & 16.8$\,\rightarrow\,$22.4$_{\textcolor{gaingreen}{\scriptstyle\mathrm{+5.6}}}$ & 44.4$\,\rightarrow\,$52.6$_{\textcolor{gaingreen}{\scriptstyle\mathrm{+8.2}}}$ \\
\midrule
pooled, as in \Mtab{tab:calib} & & 11.9$\,\rightarrow\,$13.9$_{\textcolor{gaingreen}{\scriptstyle\mathrm{+2.0}}}$ & 32.7$\,\rightarrow\,$35.9$_{\textcolor{gaingreen}{\scriptstyle\mathrm{+3.3}}}$ & 14.6$\,\rightarrow\,$17.1$_{\textcolor{gaingreen}{\scriptstyle\mathrm{+2.5}}}$ & 37.1$\,\rightarrow\,$40.9$_{\textcolor{gaingreen}{\scriptstyle\mathrm{+3.8}}}$ \\
\bottomrule
\end{tabular}}%
\ifdim\wd0>\textwidth\resizebox{\textwidth}{!}{\usebox0}\else\usebox0\fi
\caption{\textbf{Each of the 13 pooled encoders has a positive mean gain on its own, with and without fine-tuning.} Cosine $\rightarrow$ BrainPC with the gain in green, three seeds averaged within each user, mean over ten users. All 52 gains are positive; in top-1 the 95\% interval excludes zero for 12 of 13 encoders, with and without fine-tuning. Unlabelled, since \Mtab{tab:encoders} labels its five encoders within its own Holm family.}
\label{tab:sA-perenc}
\end{table*}

\begin{table*}[t]
\centering
\footnotesize
\setlength{\tabcolsep}{3.2pt}
\sbox0{%
\begin{tabular}{@{}lllcc@{\hspace{8pt}}cc@{\hspace{8pt}}cc@{}}
\toprule
 & & & \multicolumn{2}{c}{CLIP model of the encoder's paper} & \multicolumn{2}{c}{InternViT-6B} & \multicolumn{2}{c}{DINOv2-g} \\
\cmidrule(lr){4-5}\cmidrule(lr){6-7}\cmidrule(l){8-9}
Encoder & Venue & CLIP model & no calibration & full fine-tuning & no calibration & full fine-tuning & no calibration & full fine-tuning \\
\midrule
SATTC-ATM~\cite{huang2026sattc} & CVPR'26 & ViT-H/14 & 29.8$\,\rightarrow\,$33.5$_{\textcolor{gaingreen}{\scriptstyle\mathrm{+3.7}}}^{\ddagger}$ & 35.1$\,\rightarrow\,$38.5$_{\textcolor{gaingreen}{\scriptstyle\mathrm{+3.3}}}^{\ddagger}$ & 41.0$\,\rightarrow\,$45.9$_{\textcolor{gaingreen}{\scriptstyle\mathrm{+4.9}}}^{\ddagger}$ & 50.0$\,\rightarrow\,$52.6$_{\textcolor{gaingreen}{\scriptstyle\mathrm{+2.6}}}^{\ddagger}$ & 37.4$\,\rightarrow\,$42.1$_{\textcolor{gaingreen}{\scriptstyle\mathrm{+4.7}}}^{\ddagger}$ & 45.4$\,\rightarrow\,$48.6$_{\textcolor{gaingreen}{\scriptstyle\mathrm{+3.3}}}^{\ddagger}$ \\
NeuroBridge~\cite{zhang2026neurobridge} & AAAI'26 & RN50 & 40.0$\,\rightarrow\,$40.7$_{\textcolor{gaingreen}{\scriptstyle\mathrm{+0.7}}}$ & 47.4$\,\rightarrow\,$51.2$_{\textcolor{gaingreen}{\scriptstyle\mathrm{+3.8}}}^{\ddagger}$ & 49.8$\,\rightarrow\,$51.3$_{\textcolor{gaingreen}{\scriptstyle\mathrm{+1.5}}}$ & 58.6$\,\rightarrow\,$65.6$_{\textcolor{gaingreen}{\scriptstyle\mathrm{+7.0}}}^{\ddagger}$ & 41.4$\,\rightarrow\,$42.6$_{\textcolor{gaingreen}{\scriptstyle\mathrm{+1.2}}}$ & 47.2$\,\rightarrow\,$53.3$_{\textcolor{gaingreen}{\scriptstyle\mathrm{+6.1}}}^{\ddagger}$ \\
LVBP~\cite{liu2026lvbp} & AAAI'26 & RN50 & 43.8$\,\rightarrow\,$46.3$_{\textcolor{gaingreen}{\scriptstyle\mathrm{+2.5}}}$ & 58.3$\,\rightarrow\,$60.9$_{\textcolor{gaingreen}{\scriptstyle\mathrm{+2.5}}}^{\ddagger}$ & 53.9$\,\rightarrow\,$59.3$_{\textcolor{gaingreen}{\scriptstyle\mathrm{+5.4}}}^{\ddagger}$ & 72.6$\,\rightarrow\,$76.3$_{\textcolor{gaingreen}{\scriptstyle\mathrm{+3.7}}}^{\ddagger}$ & 47.1$\,\rightarrow\,$51.1$_{\textcolor{gaingreen}{\scriptstyle\mathrm{+4.1}}}^{\ddagger}$ & 63.3$\,\rightarrow\,$66.1$_{\textcolor{gaingreen}{\scriptstyle\mathrm{+2.9}}}^{\ddagger}$ \\
UBP~\cite{wu2025ubp} & CVPR'25 & RN50 & 23.8$\,\rightarrow\,$25.6$_{\textcolor{gaingreen}{\scriptstyle\mathrm{+1.8}}}^{\ddagger}$ & 24.5$\,\rightarrow\,$26.0$_{\textcolor{gaingreen}{\scriptstyle\mathrm{+1.5}}}^{\ddagger}$ & 35.2$\,\rightarrow\,$40.8$_{\textcolor{gaingreen}{\scriptstyle\mathrm{+5.6}}}^{\ddagger}$ & 35.5$\,\rightarrow\,$40.8$_{\textcolor{gaingreen}{\scriptstyle\mathrm{+5.3}}}^{\ddagger}$ & 28.6$\,\rightarrow\,$32.9$_{\textcolor{gaingreen}{\scriptstyle\mathrm{+4.4}}}^{\ddagger}$ & 27.4$\,\rightarrow\,$30.9$_{\textcolor{gaingreen}{\scriptstyle\mathrm{+3.4}}}^{\ddagger}$ \\
ATM-S~\cite{li2024atm} & NeurIPS'24 & ViT-H/14 & 21.1$\,\rightarrow\,$28.2$_{\textcolor{gaingreen}{\scriptstyle\mathrm{+7.2}}}^{\ddagger}$ & 21.3$\,\rightarrow\,$25.0$_{\textcolor{gaingreen}{\scriptstyle\mathrm{+3.7}}}$ & $^{*}$43.0$\,\rightarrow\,$50.1$_{\textcolor{gaingreen}{\scriptstyle\mathrm{+7.1}}}^{\ddagger}$ & $^{*}$57.5$\,\rightarrow\,$62.5$_{\textcolor{gaingreen}{\scriptstyle\mathrm{+5.0}}}^{\ddagger}$ & 21.9$\,\rightarrow\,$39.3$_{\textcolor{gaingreen}{\scriptstyle\mathrm{+17.4}}}^{\ddagger}$ & 26.3$\,\rightarrow\,$34.4$_{\textcolor{gaingreen}{\scriptstyle\mathrm{+8.0}}}^{\ddagger}$ \\
\bottomrule
\end{tabular}}%
\ifdim\wd0>\textwidth\resizebox{\textwidth}{!}{\usebox0}\else\usebox0\fi
\caption{\textbf{\Mtab{tab:encoders} in top-5. BrainPC improves all 30 cells, and the gain is large in 25.} Top-5, cosine $\rightarrow$ BrainPC with the gain in green. $^{*}$Trained with normalised features (\cref{sec:sA}). Holm over the 30 top-5 tests; $^{\ddagger}$large, $^{\dagger}$reliable, unmarked positive but not reliable.}
\label{tab:sA-top5}
\end{table*}

\vparagraph{Setting.}
All THINGS-EEG2 results use 63 channels and, outside \cref{tab:sA-repro} and Sec.~\ref{sec:sE-recall}, the 200 test images as the gallery.
For every user, 827 training images are held out of encoder training; the training people's responses to them choose each encoder's checkpoint, and the user's responses to them in sessions 1 and 2 are the recording.
Apart from the test-tuned upper bounds and the exceptions listed in \cref{sec:sD}, no choice of checkpoint, setting or correction sees a user's responses to the test images.
Queries average the 40 repetitions of sessions 3 and 4 (the benchmark averages all 80).
The user is whitened on the recording alone, while the training people keep the released per-session whitening; giving the user the released whitening too, BrainPC with the whole 827-image recording as bank gains about as much ($+2.58$ against $+2.20$).
Papers on this benchmark score against two galleries, the shown images (as here, and as UBP, NeuroBridge and LVBP report) or the mean of each concept's other images (as NICE reports), whose levels differ by several points, so we compare gains over cosine, not levels across papers.

\vparagraph{Encoders.}
Pooled results average 13 encoders, each with three seeds and each user held out in turn (\cref{tab:sA-perenc}).
Eight are trained towards the CLIP model of their paper (SATTC-ATM, NeuroBridge, LVBP, UBP, ATM-S, NICE, and SATTC's EEGNetV4 and EEG Conformer backbones) and five towards InternViT-6B (SATTC-ATM, NeuroBridge, UBP, NICE and EEGNetV4).
Each has a positive mean gain on its own, with and without fine-tuning.
A criterion that never sees the users, the training people's retrieval of their own held-out images, selects InternViT-6B for all five encoder families tested and the layer we use (\cref{sec:sD}).
Two encoders of \Mtab{tab:encoders} need a change to train towards the new image models.
LVBP fuses blurred views of each image from its CLIP model, so towards InternViT-6B and DINOv2-g it receives one unblurred view through the same fusion layer.
ATM-S towards InternViT-6B does not converge with its own loss (1.88 top-1) and is trained with normalised features instead (17.8), marked $^{*}$.
\Cref{tab:sA-top5} gives \Mtab{tab:encoders} in top-5.

\vparagraph{Reproductions.}
Under each paper's own protocol and released code, 11 of the 13 published THINGS-EEG2 results we ran and all five THINGS-MEG results land within one point of top-1 (\cref{tab:sA-repro}).
Both misses are SATTC rows; its released code at its pinned version gives the same numbers as our run, and we did not find the source of the difference.

\section{Encoder calibration and label budgets}
\label{sec:sB}

\vparagraph{Recipes.}
Per seed and user the 827 recorded images are split once into BrainPC's bank of 200, never used for calibration, and 627 calibration images, nested as budgets of 50, 200 and 627.
The linear head adds a zero-initialised $W\boldsymbol{z}$ to the frozen encoder's output $\boldsymbol{z}$, the last layer trains the encoder's last linear layer, low-rank adapters (rank 8, scale 2) sit on every linear layer and single-group convolution, and full fine-tuning trains every parameter of the EEG path.
All four use the symmetric contrastive loss (temperature 0.05) towards the encoder's own training targets, learning rate $10^{-3}$ ($10^{-4}$ for full fine-tuning), batches of 64 single presentations, at most 30 epochs and early stopping on a tenth of the calibration images.
Tent adapts the normalisation parameters by minimising the entropy of the recording's retrieval, for 10 epochs at $10^{-4}$.
\Mtab{tab:calib} keeps the batch-norm statistics fixed during calibration; the registered recipe updated them, which makes calibration alone weaker and BrainPC's gain on top larger (\cref{tab:sB-recipes}), so the main paper reports the recipe less favourable to BrainPC.

\begin{table}[t]
\centering
\footnotesize
\setlength{\tabcolsep}{3.2pt}
\sbox0{%
\begin{tabular}{@{}lccc@{}}
\toprule
Calibration of the encoder & \scriptsize\begin{tabular}[b]{@{}c@{}}top-1,\\cosine\end{tabular} & \scriptsize\begin{tabular}[b]{@{}c@{}}calibration\\alone\end{tabular} & \scriptsize\begin{tabular}[b]{@{}c@{}}BrainPC\\on top\end{tabular} \\
\midrule
\multicolumn{4}{@{}l}{\textit{Without labels}} \\
none & 11.9 & 0 & \gn{\textbf{+2.0}}\lrg \\
Tent~\cite{wang2021tent} & 7.5 & \ls{$-$4.4} & \gn{\textbf{+3.5}}\lrg \\
\addlinespace[2pt]
\multicolumn{4}{@{}l}{\textit{With the labels of 627 recorded images}} \\
linear head & 12.7 & \gn{+0.8} & \gn{\textbf{+2.5}}\lrg \\
last layer & 13.8 & \gn{+1.9} & \gn{\textbf{+2.6}}\lrg \\
low-rank adapters & 13.3 & \gn{+1.4} & \gn{\textbf{+2.7}}\lrg \\
full fine-tuning & 14.6 & \gn{+2.8} & \gn{\textbf{+2.5}}\lrg \\
\quad statistics updated & 13.2 & \gn{+1.3} & \gn{\textbf{+3.0}}\lrg \\
\quad two-repetition averages & 15.1 & \gn{+3.2} & \gn{\textbf{+2.0}}\lrg \\
\midrule
full fine-tuning, test-tuned & 16.0 & \gn{+4.1} & \gn{\textbf{+2.3}}\lrg \\
Tent, test-tuned & 9.1 & \ls{$-$2.8} & \gn{\textbf{+2.7}}\lrg \\
\bottomrule
\end{tabular}}%
\ifdim\wd0>\columnwidth\resizebox{\columnwidth}{!}{\usebox0}\else\usebox0\fi
\caption{\textbf{BrainPC adds 2.0 to 3.5 points of top-1 on top of every calibration of the 13 encoders.} Top-1 with cosine scoring, the gain of each calibration alone over the uncalibrated encoder (descriptive, as in \Mtab{tab:calib}), and the gain BrainPC adds on top of it, ten users. Rows none, Tent, the first four with labels and full fine-tuning test-tuned are \Mtab{tab:calib}; the indented rows vary full fine-tuning; test-tuned rows choose their settings on the test data (upper bounds). \lrg large.}
\label{tab:sB-recipes}
\end{table}

\vparagraph{Reading the table.}
BrainPC adds at least 2.0 points on every calibration of \cref{tab:sB-recipes}.
The main paper's range of 2.5 to 2.7 points covers the four labelled calibrations of \Mtab{tab:calib}; on full fine-tuning fed the recording's two-repetition averages, the strongest calibration chosen without test data that we measured, BrainPC adds 2.01.
With 50 or 200 labels every calibration alone is at or below the uncalibrated encoder, and BrainPC adds 1.97 to 2.63 on top.
Tent loses mostly by re-estimating batch-norm statistics on single presentations, far noisier than the averaged queries; re-estimating them alone lowers top-1 by 3.61.

\vparagraph{Label budgets.}
With the batch-norm statistics fixed, as in \Mtab{tab:calib}, BrainPC still adds 7.03 at all 15,713 labels of Fig.~\mref{fig:teaser}a of the main paper.
That figure fine-tunes four encoders (NICE, SATTC-ATM and NeuroBridge towards InternViT-6B, UBP towards its CLIP model) with the statistics updated, as its experiment registered, so its 627-label point (17.2 top-1) is not comparable with the 14.6 of \Mtab{tab:calib}, which pools 13 encoders with the statistics fixed.
There 8,000 labels with BrainPC beat all 15,713 without it by 3.84 (large), a comparison first seen post hoc, and with the statistics fixed by 1.40 (undetermined).
At smaller budgets the recording does not replace three or four times as many labels, since 2,000 labels with BrainPC trail 8,000 without it by 3.28 and 627 trail 2,000 by 2.21 (both large).

\section{The hubness corrections and their selection}
\label{sec:sC}

\vparagraph{The corrections side by side.}
\Cref{tab:sC-forms} writes each correction named in \Msec{sec:method}, and DBNorm and DBSN of \Mtab{tab:banks}, as implemented, in the form $s(\vq,\vg;\B)=\cos(\vq,\vg)-\alpha\,p(\vg;\B)$ of Eq.~\mref{eq:score} of the main paper where it has one, up to terms that cannot change the ranking; $\NN_k(\vg;\B)$ are the $k$ members of the bank most similar to $\vg$, and $\mu_k(\vg)$, $\sigma_k(\vg)$ the mean and standard deviation of their similarities.
CSLS thus ranks as NNN with $\alpha=\tfrac12$, and centring as NNN with $\alpha=1$ and $k=|\B|$.

\begin{table*}[t]
\centering
\footnotesize
\setlength{\tabcolsep}{4pt}
\renewcommand{\arraystretch}{1.15}
\begin{tabular}{@{}p{0.29\textwidth}p{0.67\textwidth}@{}}
\toprule
Correction & Score of gallery image $\vg$ for query $\vq$ (ranking-equivalent) \\
\midrule
NNN~\cite{chowdhury2024nnn} & $\cos(\vq,\vg)-\alpha\,\mu_k(\vg)$ \\
CSLS~\cite{conneau2018word} & $\cos(\vq,\vg)-\tfrac12\,\mu_k(\vg)$ \\
centring~\cite{suzuki2013centering} & $\cos(\vq,\vg)-\tfrac{1}{|\B|}\sum_{\vb\in\B}\cos(\vb,\vg)$ \\
inverted softmax, QB-Norm (IS)~\cite{smith2017inverted,bogolin2022qbnorm} & $\cos(\vq,\vg)-\beta^{-1}\log\sum_{\vb\in\B}e^{\beta\cos(\vb,\vg)}$ \\
QB-Norm, dynamic (DIS)~\cite{bogolin2022qbnorm} & as IS when the cosine top-1 of $\vq$ is the top-1 of some member of $\B$, else $\cos(\vq,\vg)$ \\
AS-norm, gallery half~\cite{matejka2017asnorm} & $\bigl(\cos(\vq,\vg)-\mu_k(\vg)\bigr)/\sigma_k(\vg)$ \\
mutual proximity~\cite{schnitzer2012mp} & $\Phi\bigl(\frac{\cos(\vq,\vg)-\mu(\vg)}{\sigma(\vg)}\bigr)\,\Phi\bigl(\frac{\cos(\vq,\vg)-\mu(\vq)}{\sigma(\vq)}\bigr)$, a product of two Gaussian tail probabilities, not of the form of Eq.~1 \\
\addlinespace[2pt]
\multicolumn{2}{@{}l}{\textit{With a second, gallery-side bank}} \\
DBNorm~\cite{wang2023dbnorm} & $\cos(\vq,\vg)-\frac{1}{\beta+\gamma}\Bigl(\log\sum_{\vb\in\B}e^{\beta\cos(\vb,\vg)}+\log\sum_{\vg'\in\mathcal{G}'}e^{\gamma\cos(\vg',\vg)}\Bigr)$, the inverted softmax over each bank \\
DBSN~\cite{pan2025dbsn} & $\cos(\vq,\vg)+\tau\log u_{\vg}$, with $\boldsymbol{u}$ the gallery-side scaling of ten Sinkhorn iterations between the gallery extended by $\mathcal{G}'$ and $\B$ (cost $1-\cos$, $\tau=0.01$, uniform marginals) \\
\bottomrule
\end{tabular}
\caption{\textbf{How each correction scores a gallery image, as implemented.} NNN, CSLS, centring, the inverted softmax, DBNorm and DBSN take the form of Eq.~1 of the main paper, the last two with a penalty that also uses $\mathcal{G}'$, a fixed 20\% of the training images through the image model; QB-Norm's dynamic form applies the inverted softmax to some queries only, AS-norm also rescales by $\sigma_k(\vg)$, and mutual proximity does not take that form. $\mu(\cdot)$, $\sigma(\cdot)$ without $k$ are taken over the whole bank or over the query's similarities to the gallery; $\Phi$ is the standard normal distribution function. With a fixed bank every correction is computed before the first query; fitted on the test batch it becomes transductive (\cref{sec:sG}).}
\label{tab:sC-forms}
\end{table*}

\vparagraph{Choosing the correction without the user.}
The criterion chooses NNN for each of the ten users, without that user, for 12 of the 13 encoders and for all eight NSD people (on NSD among cosine, QB-Norm's dynamic form and NNN).
DBNorm and DBSN, run later for \Mtab{tab:banks}, were not candidates.
Each training person in turn plays a new user whose recorded responses are split in half, one half the bank and the other the queries, and the correction and settings with the best mean top-1 over these pseudo-users are kept ($\alpha\in\{0.25,0.5,0.75,1\}$ and $k\in\{1,5,10\}\%$ of the bank for NNN, $\beta\in\{5,10,20,50,100\}$ for QB-Norm, $k\in\{5,10,20\}\%$ for AS-norm).
NNN reaches 14.61 top-1 on the pseudo-users, against 14.15 for the runner-up and 12.69 for cosine.
On the test data NNN scores 0.41 points below QB-Norm's dynamic form, a reliable difference the selection could not see.
\Cref{alg:sC-brainpc} summarises BrainPC; code will be released with the paper.

\begin{algorithm}[t]
\caption{BrainPC with NNN, and the choice of correction without the user}
\label{alg:sC-brainpc}
\small
\begin{algorithmic}[1]
\Require encoder $f$ (calibrated or not); unit gallery embeddings $\{\vg_j\}_{j=1}^{M}$; the user's recording averaged per image, $\{\bar{\boldsymbol{x}}_i\}_{i=1}^{N}$
\State \textbf{Choose} the correction $c$ and settings $\theta$ on the training people. For each training person $t$, split $t$'s recorded responses in half, one half as bank and the other as queries; score the queries with every $(c,\theta)$ of the grids; keep the $(c,\theta)$ with the best mean top-1 over all $t$ (NNN, $\alpha$, $k$ here)
\State $\B \gets \{\boldsymbol{b}_i\}_{i=1}^{N}$, $\boldsymbol{b}_i \gets f(\bar{\boldsymbol{x}}_i)/\lVert f(\bar{\boldsymbol{x}}_i)\rVert$ \Comment{once, before use}
\State $p_j \gets \frac{1}{k}\sum_{\boldsymbol{b}\in\NN_k(\vg_j;\B)}\cos(\boldsymbol{b},\vg_j)$ for $j=1,\dots,M$ \Comment{once, before use}
\For{each query $\bar{\boldsymbol{x}}$}
\State $\vq \gets f(\bar{\boldsymbol{x}})/\lVert f(\bar{\boldsymbol{x}})\rVert$; \ $s_j \gets \cos(\vq,\vg_j)-\alpha\,p_j$ for every $j$
\State \Return $\arg\max_j s_j$ \Comment{no gradient, no other query}
\EndFor
\end{algorithmic}
\end{algorithm}

\vparagraph{The user's bank against the paper's bank.}
Under the family of 14 tests that the experiment registered, rather than the 12 used for \Mtab{tab:banks}, 8 of its 14 differences are reliable instead of 11, since the EEG differences of NNN and both QB-Norm forms become undetermined (Holm $p$ 0.054 to 0.068).
Against a bank of the training people's responses as large as the recording, these three lead by 1.19, 1.59 and 1.55 points, reliable or large.
With mutual proximity and the CSLS form, the recording's lead over the paper's bank, $+0.65$ and $+0.81$, is a declared null.
On NSD a label needs all eight people, so DBNorm's top-1 gain with the paper's bank, $+0.48$ with seven of eight people and marked reliable in \Mtab{tab:banks}, is a declared null.
DBNorm and DBSN come from a separate prospective experiment, with its own Holm families and four fMRI encoders, as ZEBRA's saved scores lack the gallery-side bank these two need.

\section{Statistics and exceptions to the protocols}
\label{sec:sD}

\vparagraph{Statistics.}
The person is the unit; seeds, and encoders where pooled, are averaged within each person, and an effect is its mean over people with a 95\% $t$-interval and a paired $t$-test, Holm-corrected within the family of each experiment.
\emph{Reliable} means Holm $p$ below 0.05 with at least 90\% of the people moving in the effect's direction (9 of 10 on THINGS-EEG2, all 8 on NSD), \emph{large} means reliable and at least 1.5 points, and a \emph{declared null} is an effect that is not reliable and has posterior mass of at least 0.95 inside $\pm1.5$ points (flat prior); any other effect is \emph{undetermined}.
Counts of encoders are not independent tests, and THINGS-MEG, with four people, is descriptive.

\vparagraph{Exceptions to the protocols.}
Every experiment behind a claim of the main paper had a dated internal protocol, written before its first run, that fixed its design, read-outs and decision rule; these are the authors' own records, not an external registry.
The exceptions and post hoc analyses are the following.
\begin{enumerate}[label=(\arabic*),leftmargin=*,itemsep=1pt,topsep=2pt]
\item NNN replaced QB-Norm's dynamic form, which had been picked with test accuracy in view, as the scorer; it was chosen by the criterion of \cref{sec:sC}, and on the test data it scores 0.41 below the dynamic form.
\item The fixed batch-norm statistics of \Mtab{tab:calib} were adopted after one run showed drift; the registered recipe gives BrainPC a larger gain (\cref{sec:sB}).
\item That half the labels with BrainPC beat all of them was first seen post hoc (\cref{sec:sB}).
\item ATM-S towards InternViT-6B was retrained with normalised features after its registered run did not converge (\cref{sec:sA}).
\item InternViT-6B and its layer were first chosen on test accuracy and then confirmed by criteria that never see the users.
\item On NSD the labelled head averages five fits, an amendment made after the single-fit results were read (with one fit, BrainPC's gain on the MLP with a labelled head is $+1.37$ with seven of eight people, so not reliable).
\item \Mtab{tab:banks} labels its differences with a family of 12 tests where the experiment registered 14 (\cref{sec:sC}).
\item The batch comparison registered Sinkhorn decoding as well, and we restricted it to the five published corrections after the outcome (\cref{sec:sG}); the rule that BrainPC is reliable in all 15 settings while each correction is null or negative in at least one was written after the results were known.
\item The persistence and per-row bank analyses were registered after a related post hoc look at the same data; recall at ranks other than 1, 2, 5, 10 and 20, the relative gain of 17 to 21\% and the same-wrong rates are descriptive; the concentration of errors was registered to stay in place across label budgets and rises instead (Fig.~\mref{fig:teaser}b of the main paper); and the rule that picks the example users of Fig.~\mref{fig:why}a of the main paper was revised after the first picks.
\item Settings chosen on the test data (for fine-tuning, Tent, centring and the best batch correction) can only favour the method they are chosen for, never BrainPC.
\end{enumerate}
All other claims followed their protocols; relaxed reproduction checks and an implementation check, changed after launch but before any result was read, are counted as prospective.

\section{Where the errors go}
\label{sec:sE}
All numbers re-score the saved similarities of the main setting (13 encoders, three seeds, ten users) unless stated.

\subsection{After calibration the errors still go to hubs}
\label{sec:sE-hubs}
\begin{figure}[t]
  \centering
  \includegraphics[width=\columnwidth]{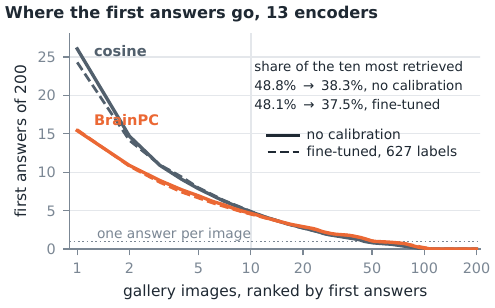}
  \caption{\textbf{BrainPC cuts the share of first answers taken by the ten most retrieved images from about 48\% to 38\%, with and without fine-tuning.}
  First answers per gallery image, images ranked by their count for each user, averaged over 13 encoders, three seeds and ten users.}
  \label{fig:sE-hubcurve}
\end{figure}

The ten most retrieved images take 48.8\% of a user's first answers without calibration and 48.1\% after full fine-tuning on 627 labels, against 17.3\% for answers spread at random, and BrainPC lowers this to 38.3\% and 37.5\%, for every user (\cref{fig:sE-hubcurve}).
Labels do not spread the errors, since each labelled calibration of \Mtab{tab:calib} other than the test-tuned one leaves the share of wrong answers that go to the ten most frequent wrong images close to where it was (51.7\% without calibration, 51.8 to 53.9\% with, each change inside the margin of 5 points registered for this read-out), and on the four encoders of the label-budget experiment the share rises from 44.3\% without labels to 47.9 to 48.4\% with 627 to 15,713 labels.
BrainPC lowers it at every calibration and budget, by 6.8 to 12.4 points (6.8 to 9.0 across label budgets), for every user.

\subsection{Recall at every rank and on a larger gallery}
\label{sec:sE-recall}
Each of the ten users gains at each rank from 1 to 20, with and without full fine-tuning; the mean gain runs from 1.98 to 3.45 points without calibration and from 2.45 to 3.74 after it.
On a gallery of 1,854 images, the 200 test images and one training image of each other concept, BrainPC raises top-1 from 2.39\% to 3.08\% without calibration and from 3.33\% to 4.17\% after full fine-tuning, $+0.69$ and $+0.85$, both reliable; only top-1 was computed on this gallery.

\subsection{The user's hubs persist through fine-tuning}
\label{sec:sE-persist}
Fine-tuning keeps a user's personal hub profile in part, 0.68 [0.64, 0.72] of the way from the agreement between two users to that between two seeds, and the same order holds on each of the 13 encoders.
The residual profile counts the first answers on each gallery image minus the mean of the other nine users of the same encoder, seed and calibration, and is compared across seeds, so that the fine-tuned encoder never shares its starting point with the profile it is compared to.
In Spearman correlation the profile before fine-tuning agrees with the one after it at 0.395, against 0.561 between two seeds of the uncalibrated encoder and 0.043 between two users; both differences are reliable for all ten users.
Of the ten largest hubs, about four stay through fine-tuning, against about six between two uncalibrated seeds and two between users.

\subsection{Averaging makes the errors systematic}
\label{sec:sE-avg}
\begin{figure}[t]
  \centering
  \includegraphics[width=\columnwidth]{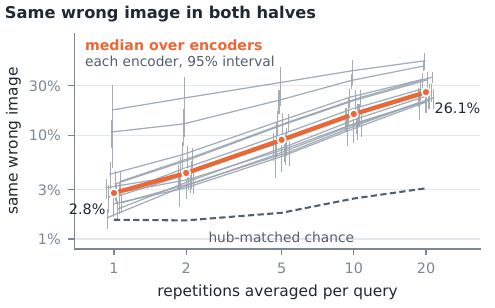}
  \caption{\textbf{With more averaging a user's wrong answers repeat.}
  Share of wrongly answered test images whose first answers under two disjoint sets of $m$ repetitions are the same wrong image, cosine scoring.
  Grey, the 13 encoders (mean and 95\% interval over users); orange, their median; dashed, the median chance level.}
  \label{fig:sE-samewrong}
\end{figure}

Of the test images a user gets wrong with two disjoint sets of $m$ repetitions, the share whose two first answers are the same wrong image rises, as a median over encoders, from 2.8\% at one presentation to 26.1\% at 20, against a chance level of 1.5 to 3.1\% (\cref{fig:sE-samewrong}); it is above chance for all ten users and for every encoder at every $m$.
In the main setting BrainPC's gain also grows with averaging, from nothing at one presentation to 2.01 points at 40 (Fig.~\mref{fig:data}b of the main paper).

\subsection{When the right answer is one of the user's hubs}
\label{sec:sE-hubq}
For the 5\% of queries whose right image is one of the user's ten cosine hubs, BrainPC moves the right image down more often than up for every user, and top-1 on them falls from 42.5\% to 37.1\%, while on the other 95\% it rises from 10.3\% to 12.7\%.
Per user and 200 queries it turns 8.4 wrong first answers right and 4.4 right ones wrong, and after full fine-tuning the hub queries fall from 47.9\% to 43.5\% and the rest rise from 12.9\% to 15.7\%.

\FloatBarrier
\section{Why each user has their own hubs}
\label{sec:sF}
A user's hub profile counts, for each of the 200 gallery images, the user's test queries that hold it among their ten best under cosine, without encoder calibration; a residual profile subtracts the other people's mean profile.
Correlations are Spearman, with 95\% intervals over the ten users.
The two users of Fig.~\mref{fig:why}a of the main paper illustrate the pooled result of \cref{fig:sE-hubcurve} and are not evidence for it.

\vparagraph{Part of the hubs belong to the user.}
A user's residual profile agrees with the same user's from other sessions far more than with an equally unseen partner's, by 0.57 [0.45, 0.69], above zero on all 13 encoders, and by 0.63 under the released whitening, so the personal profile does not come from whitening each session separately.
Each encoder was retrained with two people held out, so that user and partner are equally unseen; the profile from the test responses of sessions 1 and 2 agrees with the same user's from sessions 3 and 4 at 0.64 to 0.86 across encoders and with the partner's at 0.04 to 0.37.
The two held-out people share training data, so the effective number of people here is below ten.

\vparagraph{The recording predicts the user's hubs.}
We correlate the user's hub profile with the same top-ten count built from data recorded before the test.
The user's 200 recorded responses reach 0.57, 200 of the training people's responses to the same images 0.34, all 1,800 of them 0.49, and the image embeddings of the 200 recorded pictures 0.08.
Own minus pictures (0.49) and own minus the matched others (0.24) are reliable for all ten users; against all 1,800 others the user's lead is 0.08 [0.01, 0.14], so a large pool reveals most of a user's hubs, the shared ones, and the user's responses add the personal part.

\vparagraph{The user's deviation reproduces the user's hubs.}
We add the user's deviation, the user's mean recorded response minus the mean of the nine others', to each of the others' recorded responses in sensor space, encode them with the encoder that holds the user out, and correlate the change in the pull of Eq.~(\mref{eq:score}) with the user's residual hub profile.
The user's deviation reaches 0.51 [0.44, 0.57], above zero on all 13 encoders; another person's deviation of the same norm gives $-$0.09 and moves the pull towards its own owner's hubs instead (0.23), and the user's with permuted channels gives 0.01.

\IfFileExists{supp/tables/F_banks.tex}{\begin{table}[t]
\centering
\footnotesize
\setlength{\tabcolsep}{2.4pt}
\sbox0{%
\begin{tabular}{@{}lcccccc@{}}
\toprule
 & \scriptsize\begin{tabular}[b]{@{}c@{}}no\\calibration\end{tabular} & \scriptsize\begin{tabular}[b]{@{}c@{}}linear\\head\end{tabular} & \scriptsize\begin{tabular}[b]{@{}c@{}}last\\layer\end{tabular} & \scriptsize\begin{tabular}[b]{@{}c@{}}low-rank\\adapters\end{tabular} & \scriptsize\begin{tabular}[b]{@{}c@{}}full fine-\\tuning\end{tabular} & \scriptsize\begin{tabular}[b]{@{}c@{}}test-\\tuned\end{tabular} \\
\midrule
\multicolumn{7}{@{}l}{\textit{User's recording minus the others' responses}} \\
200 others & \gn{+1.5}\rel & \gn{+1.3}\rel & \gn{+1.5}\lrg & \gn{+1.4}\rel & \gn{+1.4}\rel & \gn{+1.3}\rel \\
1,800 others & \gn{+0.9} & \gn{+0.6}\dnl & \gn{+0.6}\dnl & \gn{+0.6}\dnl & \gn{+0.5}\dnl & \gn{+0.3}\dnl \\
\addlinespace[2pt]
\multicolumn{7}{@{}l}{\textit{The 1,800 others re-centred on the user's mean}} \\
minus own & \ls{$-$0.1}\dnl & 0.0\dnl & \gn{+0.1}\dnl & \ls{$-$0.1}\dnl & 0.0\dnl & -- \\
minus unmoved & \gn{+0.8}\dnl & \gn{+0.6}\dnl & \gn{+0.3}\dnl & \gn{+0.3}\dnl & \gn{+0.1}\dnl & -- \\
\bottomrule
\end{tabular}}%
\ifdim\wd0>\columnwidth\resizebox{\columnwidth}{!}{\usebox0}\else\usebox0\fi
\caption{\textbf{At equal size the user's recording is the better bank on every calibration; re-centred on the user's mean, all 1,800 other people's responses perform like it.} Top-1 differences in points, 13 encoders, mean over ten users, by calibration of the encoder (627 labels; test-tuned is full fine-tuning tuned on the test data). The user's bank is the 200-image recording, the others' the training people's responses to the same images (200, or all 1,800), through the same correction. In the second block the last three columns update batch-norm statistics, and the re-centred banks were not run on the test-tuned encoder (--). The $+1.5$\rel{} without calibration is 1.49. Holm along each row. \lrg{}large, \rel{}reliable, \dnl{}declared null, unmarked undetermined.}
\label{tab:sF-banks}
\end{table}
}{}
\vparagraph{What the recording supplies.}
At equal size the recording is the better bank on every calibration, by 1.29 to 1.54 points for every user (\cref{tab:sF-banks}).
Against all 1,800 others it leads by 0.93 without calibration (undetermined) and by 0.34 to 0.59 after each labelled calibration (declared nulls), so once the encoder is calibrated a large pool of other people's responses can stand in for the recording, as the Limitations note; re-centred on the user's mean, those responses perform like the user's own bank.
Centring on the user's mean, with its strength tuned on the test data, gains as much as BrainPC without calibration (0.74 more) and after a linear head (0.52 less), both declared nulls, but after full fine-tuning BrainPC leads it by 1.28 (reliable), so there the neighbourhoods within the bank matter.
Whitening each user on the recording is Euclidean alignment, so every gain of the main paper is measured on top of it, and on top of Riemannian re-centring instead BrainPC adds 1.81 without calibration and 3.14 after fine-tuning with batch-norm statistics updated (both large).

\FloatBarrier
\newcommand{\capGfig}{\textbf{BrainPC gains the same on any batch, whereas corrections fitted on the batch lead on balanced or well-averaged batches and lose ground as the batch skews.}
Top-1 gain over cosine on THINGS-EEG2, 13 encoders uncalibrated (first three panels) and fully fine-tuned on 627 labels (right), ten users, 95\% intervals, as a batch of 200 test queries goes from balanced to skewed (distinct images below each label), with queries averaging 10, 20 or 40 repetitions.
Thick line and band, BrainPC; dashed, the user's past queries added to its bank; thin lines, corrections fitted on the batch.}

\section{Corrections fitted on the test batch}
\label{sec:sG}
\begin{figure*}[t]
  \centering
  \IfFileExists{supp/figures/G_fig_batch.pdf}{\includegraphics[width=\textwidth]{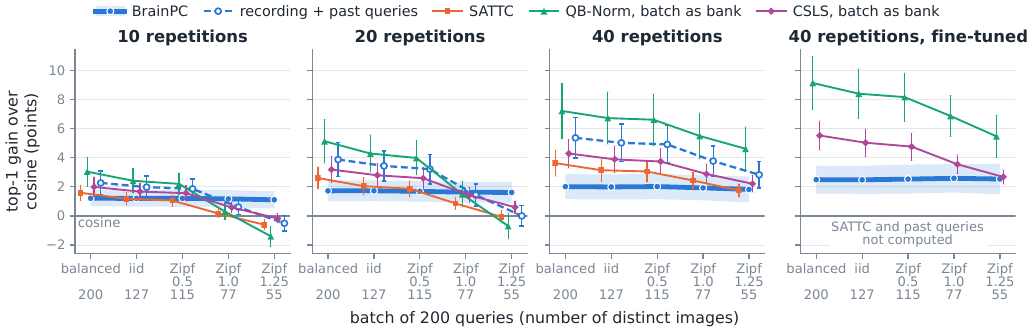}}{\fbox{\parbox[c][1.6in]{0.97\textwidth}{\centering\pending{figure batch}}}}
  \caption{\capGfig}
  \label{fig:sG-batch}
\end{figure*}

BrainPC's gain moves by at most 0.2 points across batches, whereas corrections fitted on the batch lead on balanced or well-averaged batches and lose ground as the batch skews (\cref{fig:sG-batch}).
Numbers are top-1 on THINGS-EEG2 for the 13 uncalibrated encoders and ten users, with BrainPC on the 200-image bank of \Mtab{tab:calib}.
A batch holds 200 test queries, each test image once (balanced, as in the benchmark) or drawn with replacement, uniformly (iid) or with Zipf probabilities (exponent 0.5, 1.0 or 1.25), and each query averages 10, 20 or 40 repetitions, so at 40 a repeated image is an identical row.
The five published corrections take the batch as bank, namely CSLS, QB-Norm's inverted softmax (IS) and dynamic form (DIS, which on the batch ranks as IS), LAME, and SATTC.

\vparagraph{The grid.}
The best correction, chosen per setting on the test data, leads BrainPC in 11 of 15 settings by 1.00 to 5.20 points (2.93 to 6.64 after fine-tuning), while BrainPC's gain moves by at most 0.2 points and is reliable in all 15 (\cref{fig:sG-batch}); CSLS is null or negative in one setting, IS, DIS and SATTC in three, and LAME in all.
In the other four, the two most skewed batches at 10 and 20 repetitions, BrainPC ties the best correction or leads it by up to 1.01.
Sinkhorn decoding of the batch, our own application of Sinkhorn normalisation~\cite{pan2025dbsn} to the test queries, was also in the protocol.
Counted among the corrections, it leaves BrainPC trailing in the same 11 settings and only tying in the other four ($-$0.41 to $+$0.80), because unbalanced Sinkhorn matches BrainPC there.
We restricted the main comparison to the published corrections after this result (\cref{sec:sD}).
Like every batch correction, Sinkhorn decoding needs the batch before it can score any query; BrainPC does not.

\vparagraph{SATTC.}
Fed the batch, SATTC leads BrainPC on balanced batches and trails it on the most skewed ones; fed the recording, it trails BrainPC or ties it.
SATTC whitens the queries with the batch's statistics, applies an adaptive CSLS and adds a structural expert from rank relations within the batch; we choose its components and settings per encoder, seed and user on pseudo-users from the training people, as for BrainPC.
Fed the batch, it leads BrainPC on balanced batches (by 0.38, 0.88 and 1.62 at 10, 20 and 40 repetitions, and by 3.22 at 40 with all three components on), ties it on skewed batches at 40, and trails it on the most skewed batches at 10 and 20 repetitions, by 1.68 to 2.01 at Zipf 1.25 and by 0.30 to 1.01 at Zipf 1.0, the smallest not reliable, so the range of 1.68 to 2.01 in \Msec{sec:batch} holds at Zipf 1.25 only.
Fed the recording, SATTC with chosen settings trails BrainPC by 0.45 to 0.80, and the tie of \Msec{sec:batch} holds with its whitening and adaptive CSLS both on (within 0.06 points in all nine settings).
With its released settings SATTC falls 2.95 to 4.43 below cosine on the most skewed batches.

\vparagraph{Batch size and first answers.}
With settings chosen on the training people, the batch corrections first lead reliably at 20 queries on balanced batches with 40 repetitions and at 50 with 10, and at no size up to 200 on the two most skewed batches with 10 or 20 repetitions.
Tuned on the test data they tie BrainPC on 5 or 10 queries (declared nulls) and BrainPC never reliably leads them; a single query cannot inform a batch correction.
Over a user's first ten queries the past queries alone trail BrainPC by 1.68 to 3.68 points.

\vparagraph{Past queries and stacking.}
Over whole streams, adding past queries to the bank raises BrainPC's gain at 40 repetitions on every batch, by 1.01 to 3.35 points, and lowers it on the most skewed batches at 10 and 20, by 1.61 at Zipf 1.25 and up to 0.57 at Zipf 1.0; on NSD it adds at most 0.12.
BrainPC cannot be stacked under QB-Norm, since its normalisation over the batch cancels any penalty fixed per image; with IS, subtracting $p(\vg)$ from every $c(\cdot,\vg)$ lowers both terms of $\beta\, c(\vq,\vg) - \log \sum_{\vq' \in \B} \exp(\beta\, c(\vq',\vg))$ by $\beta\, p(\vg)$.

\vparagraph{CSLS on the balanced block.}
On the benchmark's balanced block CSLS gains 4.29 on EEG with the test batch as bank and 1.78 with the whole 827-image recording, and 1.86 and 1.37 on fMRI.

\vparagraph{NSD.}
Pooled over the five encoders of \Mtab{tab:fmri}, BrainPC ties the best published correction on balanced, iid and Zipf 0.5 batches ($-$0.18 to $+$0.24, declared nulls) and leads CSLS at Zipf 1.25 by 0.81 with all eight people (reliable); at Zipf 1.0 its lead of 0.65 has seven of eight people and is a declared null, so all eight are ahead at Zipf 1.25 only.
BrainPC's gain moves by 0.34 across compositions, while CSLS falls from 1.86 to 0.67 and IS from 1.97 to $-$0.63, and the Sinkhorn variants change none of these labels.
NSD queries are three-trial averages, so repeated images are identical rows.

\vparagraph{Scope.}
The best batch correction is chosen per setting on the test data, which favours the batch side; skewed batches repeat identical queries at 40 repetitions on EEG and always on NSD; SATTC is not run on NSD; no method is compared on queries of fewer than 10 repetitions; and on EEG the comparison is top-1 only.
SCORE's batch step was not part of this study, as no public code for it was available, and the main paper's gain of up to 5.2 points refers to the five corrections compared here.

\FloatBarrier
\section{Other datasets and modalities}
\label{sec:sH}
BrainPC's gain is positive on every further dataset (\cref{tab:sH-datasets}), but the user's bank beats an equally large bank of other people's reliably only on NSD; on THINGS-EEG1 and Alljoined-1.6M that difference is a declared null.
BrainPC is NNN with the user's recording as bank, and a reliable effect needs all 8 people on NSD, 40 of 44 on THINGS-EEG1 and 18 of 20 on Alljoined-1.6M; THINGS-MEG, with four people, is descriptive (\cref{sec:sD}).

\begin{table}[t]
\centering
\footnotesize
\setlength{\tabcolsep}{2pt}
\sbox0{\begin{tabular}{@{}lcccc@{}}
\toprule
 & & & \multicolumn{2}{c}{\scriptsize user's bank minus others'} \\
\cmidrule(l){4-5}
Encoder & top-1 & top-5 & top-1 & top-5 \\
\midrule
\multicolumn{5}{@{}l}{\textit{NSD fMRI, 8 people}} \\
MLP & 9.5$\,\rightarrow\,$11.1$_{\textcolor{gaingreen}{\scriptstyle\mathrm{+1.6}}}^{\ddagger}$ & 30.2$\,\rightarrow\,$32.2$_{\textcolor{gaingreen}{\scriptstyle\mathrm{+2.0}}}^{\ddagger}$ & \textcolor{gaingreen}{+1.1}$^{\dagger}$ & \textcolor{gaingreen}{+2.2}$^{\ddagger}$ \\
CNN & 11.0$\,\rightarrow\,$12.7$_{\textcolor{gaingreen}{\scriptstyle\mathrm{+1.6}}}^{\ddagger}$ & 32.8$\,\rightarrow\,$36.4$_{\textcolor{gaingreen}{\scriptstyle\mathrm{+3.6}}}^{\ddagger}$ & \textcolor{gaingreen}{+1.4}$^{\dagger}$ & \textcolor{gaingreen}{+2.9}$^{\ddagger}$ \\
MLP + head & 14.9$\,\rightarrow\,$16.8$_{\textcolor{gaingreen}{\scriptstyle\mathrm{+1.9}}}^{\ddagger}$ & 42.3$\,\rightarrow\,$44.9$_{\textcolor{gaingreen}{\scriptstyle\mathrm{+2.6}}}^{\ddagger}$ & \textcolor{gaingreen}{+0.9}$^{\dagger}$ & \textcolor{gaingreen}{+1.4}$^{\dagger}$ \\
CNN + head & 15.9$\,\rightarrow\,$17.9$_{\textcolor{gaingreen}{\scriptstyle\mathrm{+2.0}}}^{\ddagger}$ & 44.2$\,\rightarrow\,$46.6$_{\textcolor{gaingreen}{\scriptstyle\mathrm{+2.4}}}^{\ddagger}$ & \textcolor{gaingreen}{+1.0}$^{\dagger}$ & \textcolor{gaingreen}{+1.3}$^{\dagger}$ \\
ZEBRA~\cite{wang2025zebra} & 29.7$\,\rightarrow\,$31.5$_{\textcolor{gaingreen}{\scriptstyle\mathrm{+1.8}}}^{\ddagger}$ & 56.0$\,\rightarrow\,$57.9$_{\textcolor{gaingreen}{\scriptstyle\mathrm{+1.8}}}^{\ddagger}$ & \textcolor{gaingreen}{+1.1}$^{\dagger}$ & \textcolor{gaingreen}{+1.1}$^{\dagger}$ \\
\addlinespace[2pt]
\multicolumn{5}{@{}l}{\textit{THINGS-EEG1, 44 people, single-presentation recording}} \\
NICE & 3.7$\,\rightarrow\,$4.6$_{\textcolor{gaingreen}{\scriptstyle\mathrm{+0.9}}}^{\circ}$ & 14.1$\,\rightarrow\,$16.1$_{\textcolor{gaingreen}{\scriptstyle\mathrm{+2.0}}}$ & \textcolor{gaingreen}{+0.1}$^{\circ}$ & \textcolor{gaingreen}{+0.2}$^{\circ}$ \\
NICE, InternViT-6B & 4.9$\,\rightarrow\,$6.9$_{\textcolor{gaingreen}{\scriptstyle\mathrm{+2.0}}}$ & 18.9$\,\rightarrow\,$22.4$_{\textcolor{gaingreen}{\scriptstyle\mathrm{+3.5}}}$ & \textcolor{gaingreen}{+0.4}$^{\circ}$ & \textcolor{gaingreen}{+0.5}$^{\circ}$ \\
\addlinespace[2pt]
\multicolumn{5}{@{}l}{\textit{Alljoined-1.6M, 20 people, low-cost headset}} \\
Four encoders & 5.0$\,\rightarrow\,$5.7$_{\textcolor{gaingreen}{\scriptstyle\mathrm{+0.7}}}^{\dagger}$ & 17.2$\,\rightarrow\,$19.1$_{\textcolor{gaingreen}{\scriptstyle\mathrm{+1.9}}}$ & \textcolor{gaingreen}{+0.1}$^{\circ}$ & \textcolor{gaingreen}{+0.2}$^{\circ}$ \\
Five encoders & 4.6$\,\rightarrow\,$5.2$_{\textcolor{gaingreen}{\scriptstyle\mathrm{+0.6}}}^{\circ}$ & 16.2$\,\rightarrow\,$17.8$_{\textcolor{gaingreen}{\scriptstyle\mathrm{+1.6}}}^{\ddagger}$ & \textcolor{gaingreen}{+0.1}$^{\circ}$ & \textcolor{gaingreen}{+0.2}$^{\circ}$ \\
Four + head$^{\ast}$ & 4.0$\,\rightarrow\,$4.4$_{\textcolor{gaingreen}{\scriptstyle\mathrm{+0.4}}}^{\circ}$ & -- & \textcolor{gaingreen}{+0.1}$^{\circ}$ & -- \\
\addlinespace[2pt]
\multicolumn{5}{@{}l}{\textit{THINGS-MEG, 4 people, single-presentation recording}} \\
33 configurations & 3.0$\,\rightarrow\,$3.5$_{\textcolor{gaingreen}{\scriptstyle\mathrm{+0.5}}}$ & 11.1$\,\rightarrow\,$12.5$_{\textcolor{gaingreen}{\scriptstyle\mathrm{+1.4}}}$ & \textcolor{gaingreen}{+0.6} & \textcolor{gaingreen}{+1.4} \\
\bottomrule
\end{tabular}
}%
\ifdim\wd0>\columnwidth\resizebox{\columnwidth}{!}{\usebox0}\else\usebox0\fi
\caption{\textbf{BrainPC's gain is positive in every cell, but only on NSD is the user's bank reliably better than an equally large bank of other people's.}
Cosine $\rightarrow$ BrainPC with the gain in green, and the user's bank minus an equally large bank of the training people's responses (points, mean over people). NSD as in \Mtab{tab:fmri}; the THINGS-EEG1 and THINGS-MEG recordings are single presentations, Alljoined-1.6M's headset has 32 channels; $^{\ast}$with a labelled head fitted on 627 recorded images, top-5 not computed (--). Holm within each column of each block, except Alljoined-1.6M top-1 (its 14 registered tests) and the head row (its three registered tests); THINGS-MEG, with four people, is unlabelled (\cref{sec:sD}). $^{\ddagger}$large, $^{\dagger}$reliable, $^{\circ}$declared null, unmarked undetermined.}
\label{tab:sH-datasets}
\end{table}

\subsection{NSD fMRI}
\label{sec:sH-nsd}
On NSD BrainPC raises top-1 by 1.61 to 1.98 points and top-5 by 1.84 to 3.62, large on every encoder, and all 80 per-person gains are positive.
The user's bank beats all 7,000 training responses by 0.80 to 1.43 points of top-1 (0.80 and 0.93 with a labelled head), and an equally unseen partner's, the seventh person, by 1.24 on MLP and 1.38 on CNN, reliably and for all eight people.
NSD~\cite{allen2022nsd} has eight people, each held out in turn, and a response is an image's three-trial average on a visual-cortex flat map.
The queries are the user's responses to the 872 images all eight people saw, scored 200-way over 30 random subsets; of the images only the user saw, 1,000 form the recording (about four scan sessions) and the labelled head uses the labels of another 1,000.
NSD spreads each image's presentations over its sessions, so the recording shares scan sessions with the test images.
MLP and CNN are trained with a symmetric InfoNCE loss towards OpenCLIP ViT-bigG~\cite{cherti2023openclip} embeddings, each seed on six of the seven training people with the checkpoint chosen on the seventh, and the labelled head averages five fits.
ZEBRA~\cite{wang2025zebra} was retrained from its released code with each person held out; it trained on the images each training person alone saw, so for ZEBRA their bank responses are in-sample while the user's are not.
The criterion of \Msec{sec:method} selects NNN in all eight folds.

\subsection{THINGS-EEG1}
\label{sec:sH-eeg1}
THINGS-EEG1~\cite{grootswagers2022thingseeg1} records each of its 44 people in one session that shows every training image once and 200 test images 12 times, so the recording is the user's single presentation of 2,220 held-out images, from the same session as the queries.
NICE~\cite{song2024nice} towards its CLIP model and towards InternViT-6B~\cite{chen2024internvl} is trained on the other 43 people with one seed and read at the last of 50 epochs, and NNN uses THINGS-EEG2's median setting.
BrainPC's top-1 gain is 0.91 (a declared null) and 2.02 (undetermined, 35 of 44 people), and the user's bank does no better than the training people's (declared nulls in all four cells of \cref{tab:sH-datasets}, and against all 19,980 of their responses), so with a single-presentation recording the gain is not specific to the user.
Rerunning THINGS-EEG2 in this regime (scored with QB-Norm's dynamic form, as registered), a single presentation per recorded image and 12-repetition queries take the user's bank from 2.62 to 0.85 points over cosine and its user-specific part from 2.00 to 0.92, so most of THINGS-EEG1's drop is its regime.

\subsection{Alljoined-1.6M}
\label{sec:sH-alljoined}
Alljoined-1.6M~\cite{xu2025alljoined16m} recorded 20 people with a low-cost 32-channel headset on THINGS-EEG2's images, and we apply THINGS-EEG2's protocol to four registered encoders (NICE, UBP, and NICE and EEGNetV4 towards InternViT-6B; a fifth adds UBP's image prior), with each session whitened on its own training trials, test sessions included.
BrainPC adds 0.70 points of top-1 (reliable) and 1.92 of top-5 (undetermined, 17 of 20 people), but the user's bank does no better than the training people's (declared nulls), so with this headset the gain is not specific to the user.
A linear head fitted on single presentations of 627 recorded images lowers top-1 from 4.98 to 3.97 with no person improving, BrainPC then adds 0.40 (declared null), and the same code on THINGS-EEG2 gives 3.03 on top of the head.

\subsection{THINGS-MEG}
\label{sec:sH-meg}
On THINGS-MEG~\cite{hebart2023thingsmeg} the recording is the user's single presentation of 992 held-out images, from the sessions of the test, the queries average 12 repetitions, and we pool 33 encoder configurations.
In top-5, the registered primary metric here, BrainPC gains 1.37 for three of four people and the user's bank leads the others' by 1.44 for all four, both descriptive with four people (\cref{sec:sD}), so nothing is established.

\end{document}